\documentclass[11pt]{article}

\def\aclmode{preprint}
\usepackage[\aclmode]{acl}
\ifdefined\sltclines
  \usepackage[switch,mathlines]{lineno}
  
  \AtBeginDocument{\linenumbers}
\fi

\usepackage{fontspec}
\usepackage{microtype}
\usepackage{graphicx}
\usepackage{booktabs}
\usepackage{array}
\usepackage{xcolor}

\newfontfamily\tamilfont[Path=./fonts/,Extension=.otf,UprightFont=*-Regular,
  BoldFont=*-Bold,ItalicFont=*-Italic,BoldItalicFont=*-BoldItalic,
  Script=Tamil,Scale=MatchLowercase]{NotoSerifTamil}
\newfontfamily\tamilsansfont[Path=./fonts/,Extension=.otf,UprightFont=*-Regular,
  BoldFont=*-Bold,Script=Tamil,Scale=MatchLowercase]{NotoSansTamil}
\newif\ifhtmlpaper
\ifdefined\tamilfont\else\htmlpapertrue\fi
\providecommand\tamilfont{}
\providecommand\tamilsansfont{}
\newcommand{\ta}[1]{{\tamilfont #1}}

\newcommand{\sltc}{SLTC}           %
\newcommand{\eg}{e.g.,\ }

\newcommand{\sltcdef}[2]{\expandafter\def\csname sltc@#1\endcsname{#2}}
\newcommand{\sltcstat}[1]{\ifcsname sltc@#1\endcsname\csname sltc@#1\endcsname\else ??\fi}

\sltcdef{dedup/audit/mean}{0.93}
\sltcdef{dedup/audit/min}{0.80}
\sltcdef{dedup/audit/pairs}{300}
\sltcdef{dedup/bands}{20}
\sltcdef{dedup/crossclusters}{230,392}
\sltcdef{dedup/inoverlap}{1,400}
\sltcdef{dedup/rows}{6}
\sltcdef{dedup/verify}{exact}
\sltcdef{genre/news/wpct}{81}
\sltcdef{label/variety/wpct}{57}
\sltcdef{newsstrata/wpct}{87}
\sltcdef{pii/account}{646}
\sltcdef{pii/email}{4,059}
\sltcdef{pii/nic}{429}
\sltcdef{pii/phone}{24,249}
\sltcdef{reason/duplicate/containment/docs}{28,279}
\sltcdef{reason/duplicate/containment/wordsM}{5.33}
\sltcdef{registry/blocked}{8}
\sltcdef{registry/excluded}{10}
\sltcdef{registry/notreleased}{63}
\sltcdef{registry/permissionrequired}{31}
\sltcdef{registry/pilot}{8}
\sltcdef{registry/unreachable}{6}
\sltcdef{rule/privacy_register/wordsM}{26.6}
\sltcdef{sources}{119}
\sltcdef{tier/gated_research/wpct}{90}
\sltcdef{tier/open/wpct}{10}
\sltcdef{wordsM}{295.9}

\def\sltcreview{review}
\ifx\aclmode\sltcreview
  \newcommand{\sltcrelease}{The corpus and the tools will be released with the paper.}
\else
  \newcommand{\sltcrelease}{The corpus and the tools are available at the links on the first page.}
\fi

\makeatletter
\newcommand{\eix}[1]{\ifcsname eix@#1\endcsname\csname eix@#1\endcsname\else ??\fi}
\@namedef{eix@cov.news_docs_pre2009}{1,659}
\@namedef{eix@cov.news_sources}{60}
\@namedef{eix@cov.news_sources_pre2009}{2}
\@namedef{eix@cov.pct_words_2020plus}{57.1}
\@namedef{eix@cov.pct_words_pre2010}{2.8}
\@namedef{eix@cov.upcountry_pct_2020plus}{92}
\@namedef{eix@dr.all.kinra}{$-$0.17}
\@namedef{eix@dr.all.kinra_hi}{$-$0.10}
\@namedef{eix@dr.all.kinra_lo}{$-$0.24}
\@namedef{eix@dr.all.kinra_n}{32}
\@namedef{eix@dr.all.kinra_neg}{25}
\@namedef{eix@dr.all.kinra_q}{0.001}
\@namedef{eix@dr.all.million}{+0.23}
\@namedef{eix@dr.all.million_hi}{+0.33}
\@namedef{eix@dr.all.million_lo}{+0.13}
\@namedef{eix@dr.all.sanskrit}{$-$0.06}
\@namedef{eix@dr.all.sanskrit_q}{0.062}
\@namedef{eix@dr.kinra_first3}{0.51}
\@namedef{eix@dr.kinra_indian}{0.04}
\@namedef{eix@dr.kinra_last3}{0.40}
\@namedef{eix@dr.lk.million_q}{0.015}
\@namedef{eix@dr.lk.sanskrit}{$-$0.05}
\@namedef{eix@dr.lk.sanskrit_hi}{+0.01}
\@namedef{eix@dr.lk.sanskrit_lo}{$-$0.10}
\@namedef{eix@flt.all.in10}{3.4}
\@namedef{eix@flt.all.in10_hi}{4.8}
\@namedef{eix@flt.all.in10_lo}{2.1}
\@namedef{eix@flt.all.ratio10}{4.8}
\@namedef{eix@flt.all.ratio10_hi}{8.3}
\@namedef{eix@flt.all.ratio10_lo}{3.2}
\@namedef{eix@flt.all.sl10}{16.6}
\@namedef{eix@flt.all.sl10_hi}{17.8}
\@namedef{eix@flt.all.sl10_lo}{15.2}
\@namedef{eix@flt.len.ratio10}{5.6}
\@namedef{eix@flt.len.ratio10_hi}{9.9}
\@namedef{eix@flt.len.ratio10_lo}{3.3}
\@namedef{eix@flt.n_in}{22,670}
\@namedef{eix@flt.n_sl}{108,150}
\@namedef{eix@geo.in_docs}{53,712}
\@namedef{eix@geo.in_pct_docs_any}{0.95}
\@namedef{eix@geo.n_outlets_upcountry}{7}
\@namedef{eix@geo.ne_eastern}{67}
\@namedef{eix@geo.ne_eastern_hi}{84}
\@namedef{eix@geo.ne_eastern_lo}{60}
\@namedef{eix@geo.ne_national}{40}
\@namedef{eix@geo.ne_national_hi}{52}
\@namedef{eix@geo.ne_national_lo}{35}
\@namedef{eix@geo.ne_northern}{71}
\@namedef{eix@geo.ne_northern_hi}{75}
\@namedef{eix@geo.ne_northern_lo}{65}
\@namedef{eix@geo.ne_upcountry}{21}
\@namedef{eix@geo.ne_upcountry_hi}{22}
\@namedef{eix@geo.ne_upcountry_lo}{13}
\@namedef{eix@geo.pct_docs_any}{38.7}
\@namedef{eix@hd.composite_diaspora}{0.64}
\@namedef{eix@hd.composite_diff}{0.06}
\@namedef{eix@hd.composite_hi}{0.18}
\@namedef{eix@hd.composite_homeland}{0.70}
\@namedef{eix@hd.composite_lo}{$-$0.04}
\@namedef{eix@nov.host_present_words_pct}{96.1}
\@namedef{eix@nov.lb_words_hi}{85.8}
\@namedef{eix@nov.lb_words_lo}{70.8}
\@namedef{eix@nov.lb_words_pct}{79.8}
\@namedef{eix@nov.new_words_hi}{93.5}
\@namedef{eix@nov.new_words_lo}{86.4}
\@namedef{eix@nov.new_words_pct}{90.4}
\@namedef{eix@nov.rows_fineweb2}{5,569,954}
\@namedef{eix@nov.rows_glotcc}{353,676}
\@namedef{eix@nov.rows_hplt2}{6,105,834}
\@namedef{eix@nov.web2022_hi}{89.2}
\@namedef{eix@nov.web2022_lo}{77.5}
\@namedef{eix@nov.web2022_new_words_pct}{84.4}
\@namedef{eix@nov.web_urls_on_sltc_sites}{490,425}
\@namedef{eix@var.composite_indian}{0.06}
\@namedef{eix@var.composite_sl_max_stratum}{0.75}
\@namedef{eix@var.composite_sl_min_stratum}{0.66}
\@namedef{eix@var.kinra_q}{0.048}
\@namedef{eix@var.lk_min_q}{0.25}
\@namedef{eix@var.n_in_outlets}{52}
\@namedef{eix@var.n_indices}{6}
\@namedef{eix@var.n_indices_no_overlap}{4}
\@namedef{eix@var.n_sl_outlets}{57}
\@namedef{eix@var.sanskrit_diaspora}{0.60}
\@namedef{eix@var.sanskrit_eastern}{0.77}
\@namedef{eix@var.sanskrit_national}{0.62}
\@namedef{eix@var.sanskrit_q}{0.003}
\@namedef{eix@var.sanskrit_upcountry}{0.76}
\@namedef{eix@wf.duplicate_pct}{12.2}
\@namedef{eix@wf.inscope_words_m}{417.2}
\@namedef{eix@wf.kept_pct}{70.9}
\@namedef{eix@wf.privacy_register_pct}{6.4}
\@namedef{eix@wf.released_docs}{1,867,935}
\@namedef{eix@wf.released_words_m}{295.9}
\makeatother

\title{SLTC: A Provenance-Labelled Corpus of Sri Lankan Tamil and\\
  an Analysis of Variety Bias in Tamil Web Data}

\ifhtmlpaper
\author{
  Luxshan Thavarasa\\ Independent Researcher, Sri Lanka\\ luxshan.20@cse.mrt.ac.lk
  \And
  Krishnakumar Lainitha\\ Independent Researcher, Sri Lanka\\ krishnakumarl.20@uom.lk
  \And
  Sivasuthan Sukumar\\ Department of Computer Science and Engineering, University of Moratuwa, Sri Lanka\\ sivasuthan.26@cse.mrt.ac.lk
  \And
  Piratheepan Mathivathanan\\ Department of Electrical and Electronic Engineering, University of Peradeniya, Sri Lanka\\ E20293@eng.pdn.ac.lk
  \And
  Jubeerathan Thevakumar\\ Department of Computer Science and Engineering and Department of Information Technology, University of Moratuwa, Sri Lanka\\ jubeerathan.25@cse.mrt.ac.lk
}
\else
\author{
  \textbf{Luxshan Thavarasa}\textsuperscript{1},
  \textbf{Krishnakumar Lainitha}\textsuperscript{1},
  \textbf{Sivasuthan Sukumar}\textsuperscript{2},\\
  \textbf{Piratheepan Mathivathanan}\textsuperscript{3},
  \textbf{Jubeerathan Thevakumar}\textsuperscript{2,4}
\\
  \textsuperscript{1}Independent Researcher\\
  \textsuperscript{2}Department of Computer Science and Engineering, University of Moratuwa\\
  \textsuperscript{3}Department of Electrical and Electronic Engineering, University of Peradeniya\\
  \textsuperscript{4}Department of Information Technology, University of Moratuwa\\
  Sri Lanka
\\
  {\small\texttt{luxshan.20@cse.mrt.ac.lk}, \texttt{krishnakumarl.20@uom.lk}, \texttt{sivasuthan.26@cse.mrt.ac.lk},}\\
  {\small\texttt{E20293@eng.pdn.ac.lk}, \texttt{jubeerathan.25@cse.mrt.ac.lk}}\\
  {\footnotesize\raisebox{-0.2em}{\includegraphics[height=1.05em]{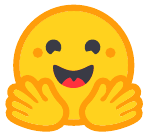}}\,Dataset: \href{https://huggingface.co/datasets/Luxshan/sl-tamil-corpus}{\texttt{huggingface.co/datasets/Luxshan/sl-tamil-corpus}}}\\
  {\footnotesize\raisebox{-0.15em}{\includegraphics[height=0.95em]{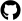}}\,Code and tools: \href{https://github.com/Luxshan2000/sri-lankan-tamil-corpus}{\texttt{github.com/Luxshan2000/sri-lankan-tamil-corpus}}}
}
\fi

\begin{document}
\maketitle
\ifhtmlpaper
\noindent\textbf{Dataset:} \href{https://huggingface.co/datasets/Luxshan/sl-tamil-corpus}{huggingface.co/datasets/Luxshan/sl-tamil-corpus}\\
\textbf{Code and tools:} \href{https://github.com/Luxshan2000/sri-lankan-tamil-corpus}{github.com/Luxshan2000/sri-lankan-tamil-corpus}
\fi

\begin{abstract}
Tamil is an official language in Sri Lanka, Singapore and Tamil Nadu, India, but most
Tamil resources are built from Indian text, and large corpora give both
Sri Lankan and Indian Tamil one language code. We call this the \emph{Indian-Tamil default}. To
measure it, we present \sltc, a corpus of Sri Lankan Tamil with
\sltcstat{wordsM}M words from \sltcstat{sources} sources. It covers regional,
community and Sri Lankan Tamil diaspora news, and parliamentary, official, religious and
heritage text, and records each document's source. We report three
findings. First, Sri Lankan and diaspora sites supply 9--12\% of Tamil words
in three multilingual web corpora (FineWeb2, HPLT~v2, GlotCC), close to Sri Lanka's speaker share, yet
none labels this text. Second, quality filters, which discard text that a reference language
model finds unusual, remove Sri Lankan news 3.0--5.6$\times$ as often as Indian news when we re-implement them with 4-gram reference models. Third,
in news writing the two varieties differ modestly overall. The difference is
near-categorical for most words that name shared referents, such as
\emph{police} and \emph{hospital}, and in four families of conventions: loan
spelling, word-initial vowels, formal vocabulary and grammatical markers. A classifier
separates the varieties on unseen outlets after names, institutions and these
words are masked (macro-F1 0.97), although a topic effect is not ruled out. We release our corpus, \sltc, with a
tokenizer, a spell checker and a word completer trained on it.
\end{abstract}

\section{Introduction}
\label{sec:intro}

Tamil is an official language of Sri Lanka, Singapore and the Indian state of
Tamil Nadu, and Sri Lanka and India write it to a shared standard
\citep{sarveswaran2024morphsyntax}. Its language technology is built
mostly from Indian Tamil. Sri Lanka has at most about 7\% of Tamil speakers,
and Indian sites supply 46--60\% of the Tamil words in open web
corpora (\S\ref{sec:audit}). Curated collections are Indian by design,
FLORES-200 specifies Chennai Tamil \citep{nllb2022}, and every large corpus
files all Tamil under one language code (\S\ref{sec:background}). Indian Tamil
thus stands in for \emph{Tamil}, which we call the \emph{Indian-Tamil
default}. Indian Tamil is a legitimate standard. The problem is the missing
label: without it, Sri Lankan text is absorbed into ``Tamil'', and its absence
cannot be seen, measured or corrected.

The absorbed variety is a written tradition of its own. It is produced by
Tamils of the North and East, Malaiyaha (Hill Country) Tamils, Sri Lankan
Muslims and the Sri Lankan Tamil diaspora. It has its own words for shared things
(\ta{வைத்தியசாலை} `hospital' for Indian \ta{மருத்துவமனை}), and it names a
different state's institutions. Language models default to
majority varieties and well-represented cultures
\citep{fleisig-etal-2024-linguistic,naous-etal-2024-beer,myung2024blend}. For
Tamil, neither the difference between the varieties nor the place of Sri
Lankan text in the data has been measured.

\begin{figure*}[t]
\centering
\includegraphics[width=\textwidth]{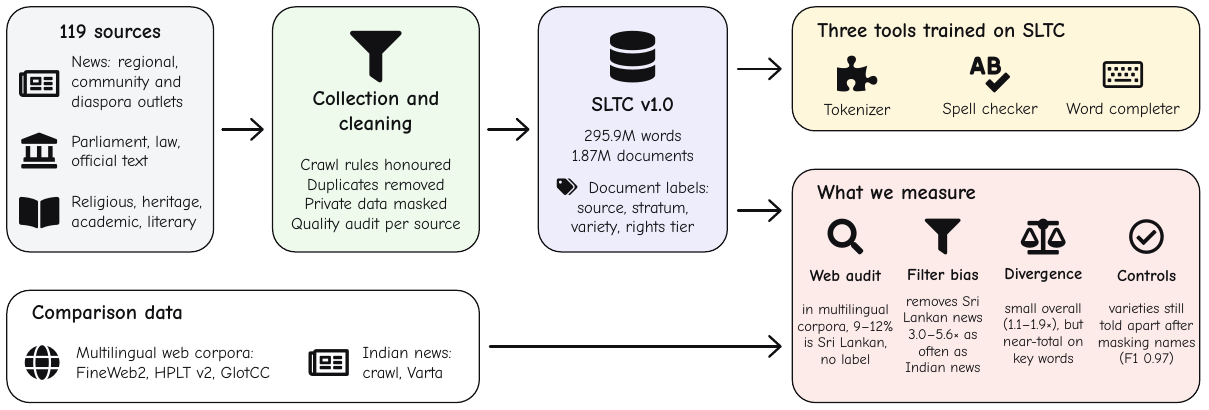}
\caption{Overview of this work. Text from 119 sources is collected and
cleaned into \sltc, where every document keeps its labels. The corpus is used
to train three tools and, together with three multilingual web corpora and Indian news, to
measure how Sri Lankan Tamil is treated in Tamil web data.}
\label{fig:system}
\end{figure*}

\begin{figure*}[t]
\centering
\includegraphics[width=\textwidth]{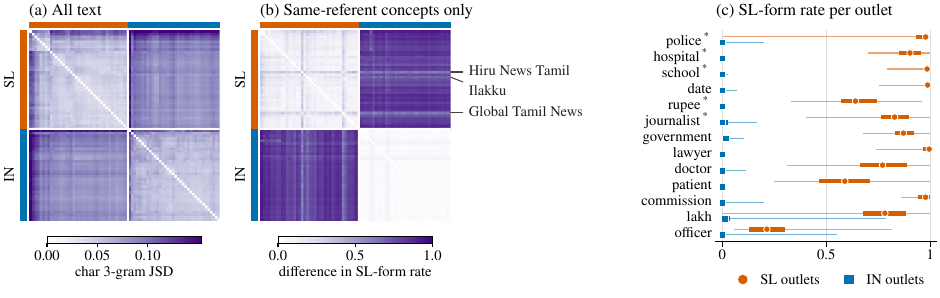}
\caption{Modest globally, near-categorical locally. Each cell compares two news
outlet groups. Rows and columns share one order, Sri Lankan (SL) groups
first, so the diagonal blocks are within-country pairs. (a)~Jensen--Shannon
divergence (JSD) of character 3-grams in entity-masked text: cross-country
pairs diverge consistently but only modestly more. (b)~Divergence in the
choice between the Sri Lankan and Indian forms of the concepts of
Table~\ref{tab:concepts}: two near-categorical blocks. Labels mark the three
Sri Lankan groups closest to Indian usage. (c)~Share of the Sri Lankan form
per concept: median, interquartile range and range over outlet groups ($^*$:
listed before any data were inspected). Cluster views are in
Figures~\ref{fig:dendrogram} and~\ref{fig:docmap}.}
\label{fig:divergence}
\end{figure*}

Figure~\ref{fig:system} gives an overview. We build a corpus that keeps the
label. With it we ask what multilingual web corpora hold and what filters remove (the
\emph{data}), where the varieties differ (the \emph{language}), and whether
the difference survives masking controls (the \emph{signal}). We find that the difference is
\emph{modest globally but near-categorical locally} (Figure~\ref{fig:divergence}).
Over all words, divergence between news outlet groups (outlets merged by
owner) of different countries is about 1.3 times that between groups within a
country, a clear but modest excess. Yet on most of a
closed set of words for things both countries share, and on a few spelling
and grammar conventions, the two
countries' outlets almost never agree.

\paragraph{Contributions.}
\textbf{(1)~\sltc}: \sltcstat{wordsM}M words of written Sri Lankan Tamil from
\sltcstat{sources} sources, with per-document labels that separate text
\emph{written by Sri Lankans} from text \emph{about Sri Lanka}, a quality
audit, privacy filtering and rights tiers (\S\ref{sec:sltc}).
\textbf{(2)~Present but unlabelled:} in three multilingual web corpora, Sri Lankan and diaspora sites supply
9--12\% of the Tamil words (5.6--8.0\% without unconfirmed sites), and none
labels this text. Quality filters based on reference
language models, as we re-implement them, remove Sri Lankan news
3.0--5.6$\times$ as often as Indian news (\S\ref{sec:audit}).
\textbf{(3)~Modest globally, near-categorical locally:} word divergence is
1.1--1.9$\times$ the within-country baseline, but most words for shared referents and
four families of conventions separate the countries' outlets. The signal
passes masking controls with decision rules fixed in advance
(\emph{pre-registered}, \S\ref{sec:divergence}--\ref{sec:controls}), but
a topic effect is not ruled out.
\textbf{(4)~Three tools} trained on \sltc: a tokenizer, a spell checker and a
word completer that treat Sri Lankan forms as normal Tamil and run on a laptop
(\S\ref{sec:tools}). \sltcrelease

\section{Background and Related Work}
\label{sec:background}

\paragraph{Sri Lankan Tamil.}
Tamil is an official and national language of Sri Lanka
\citep{srilankaconstitution2023}. It is written by Sri Lanka Tamils of the
North and East, by Malaiyaha Tamils (``Indian Tamil'' in the census), by most
Sri Lankan Muslims, whose Tamil is a recognised social dialect, and by a
diaspora \citep{dcs2024census,nuhman2007srilankanmuslims}. Descriptions agree
that written Tamil in the two countries shares its structure but diverges in
vocabulary and terminology \citep{sarveswaran2024morphsyntax}. Sri Lankan
terminology developed separately, which motivated a \texttt{ta-LK} locale
\citep{sarveswaran2009localisation}, and colloquial Jaffna words entered Sri
Lankan literary Tamil \citep{suseendirarajah1999studies}. Speech diverges
more but is well described only for Jaffna, so we measure edited news, where
the shared standard is strongest. We group sources by region and community
into \emph{strata} and report each group separately.

\paragraph{Tamil and Indic corpora.}
Web-scale corpora (CulturaX, MADLAD-400, HPLT~v2, FineWeb2, GlotCC;
\citealp{nguyen2023culturax,kudugunta2023madlad,burchell2025hplt,
penedo2025fineweb2,kargaran2024glotcc}) store all Tamil under one code.
Curated Indic collections (IndicCorp, \citealp{kakwani-etal-2020-indicnlpsuite,
doddapaneni-etal-2023-towards}; Sangraha, \citealp{khan2024indicllmsuite};
Varta, \citealp{aralikatte2023varta}) cover India by design, and a recent
Tamil-first model draws 98\% of its training pool from Common Crawl
derivatives \citep{kumaresan2026agaram}. Evaluation data are no different:
FLORES-200 specifies Chennai Tamil \citep{nllb2022}, MILU is
India-centric \citep{verma2025milu}, DIALECTBENCH has no Tamil
\citep{faisal2024dialectbench}, and Jaffna Tamil is described as largely
excluded from computational resources \citep{mahaganapathy-etal-2026-bridging}.
Web corpora have been audited for quality and content
\citep{kreutzer2022quality,dodge-etal-2021-documenting}, but to our
knowledge none reports where Tamil web text comes from or what filters do
to a minority variety.

\paragraph{Variety-labelled corpora elsewhere.}
Other pluricentric languages, which have several national standards, have
variety-labelled corpora: national components of ICE and GloWbE for English
\citep{greenbaum1991ice,davies2015glowbe}, country-tagged web corpora
\citep{ljubesic-klubicka-2014-bs,dunn2020cglu,dunn-adams-2020-geographically},
Arabic dialect corpora \citep{bouamor-etal-2018-madar,
abdul-mageed-etal-2020-nadi} and European and Brazilian Portuguese data
\citep{rodrigues2023albertina,sousa2025ptbrvarid}. Our corpus fills this role for
Sri Lankan Tamil (Table~\ref{tab:positioning}).

\begin{table}[t]
\centering\footnotesize
\setlength{\tabcolsep}{2pt}
\begin{tabular}{@{}>{\raggedright\arraybackslash}p{2.05cm}>{\raggedright\arraybackslash}p{1.75cm}>{\raggedright\arraybackslash}p{1.85cm}>{\raggedright\arraybackslash}p{1.2cm}@{}}
\toprule
Work & Data & Labels & Measures \\
\midrule
FineWeb2, HPLT, GlotCC & web & URL & -- \\
IndicCorp, Sangraha & India-scoped & -- & -- \\
Varta & IN news & outlet, date & -- \\
CeyNews & SL news, 3 outlets & outlet & tasks \\
Jaffna project & text (planned) & region, genre & -- \\
TaLK, EmoTa & SL speech & district, emotion & ASR \\
EnSiTa & parallel & domain & MT \\
\textbf{\sltc\ (ours)} & SL text & stratum, label type & origin, variety \\
\bottomrule
\end{tabular}
\caption{The closest corpora and Sri Lankan Tamil resources, as described in
the cited work. \emph{Labels}: per-document information on provenance beyond a
language code. \emph{Measures}: the tasks a resource supports or, for \sltc,
the Sri Lankan--Indian difference and where Sri Lankan text sits in web
data.}
\label{tab:positioning}
\end{table}

\paragraph{Sri Lankan Tamil resources.}
CeyNews holds 360,973 articles from three Colombo broadcasters with three
classification tasks \citep{sivakulasingam-etal-2026-ceynews}. Its ITN portion
is absent from our corpus and could serve as an independent test set. The
University of Jaffna has announced a text corpus with region and genre fields
\citep{talkprojectsite}.
Sri Lankan Tamil speech is covered by TaLK across 22 districts
\citep{thillainathan-etal-2026-talk} and by EmoTa with emotion labels
\citep{thevakumar-etal-2025-emota}, and EnSiTa adds English--Sinhala--Tamil
parallel data \citep{ranathunga2026ensita}. A Sri Lankan morphological analyser
covered 84.7\% of word types in Indian news, failing mainly on lexical
differences \citep{sarveswaran2021thamizhimorph}.

\paragraph{Variety identification and defaults.}
Discriminating national varieties is a long-standing task
\citep{goutte-etal-2016-discriminating,jauhiainen2019lidsurvey,
lui-cook-2013-classifying}. DSL-TL showed that provenance labels are not
variety labels \citep{zampieri2023dsltl}. Topic is the known confound, since a
classifier can learn what a text is about instead of how it is written
\citep{kumar-etal-2019-topics,pryzant-etal-2018-deconfounded,
stamatatos-2017-authorship,sapkota-etal-2015-character}, and corpus comparison
needs within-corpus baselines \citep{kilgarriff2001comparing,
lijffijt2016significance}. Dialect gaps in NLP are well documented
\citep{ziems-etal-2022-value,kantharuban-etal-2023-quantifying,
joshi2024dialectsurvey}. Large language models (LLMs) default to
``standard'' English \citep{fleisig-etal-2024-linguistic}, judge dialect
speakers unequally \citep{hofmann2024dialectprejudice} and favour Western
entities in Arabic contexts \citep{naous-etal-2024-beer}. To our knowledge,
none of this work covers Tamil's national varieties.

\section{Sri Lankan Tamil in Existing Data, and What We Collected}
\label{sec:data}

\subsection{How Sri Lankan is Tamil web data?}
\label{sec:audit}

We audit the \emph{provenance} of Tamil web text, that is, which site
published it and where that site is based. The audit covers the complete Tamil
subsets of FineWeb2 (5.57M documents), HPLT~v2 cleaned (6.11M) and GlotCC~v1
(0.35M), three recent open web corpora for language-model training, and keeps counts only. Each \emph{site} gets an
origin label from rules applied in order: a \texttt{.lk} domain, the \sltc\
source registry (outlets run from abroad count as diaspora), a model-assisted
list of the largest sites, and country domains in a sampled tail
(Appendix~\ref{app:audit}).

\begin{table}[t]
\centering\footnotesize
\setlength{\tabcolsep}{3pt}
\begin{tabular}{@{}lccc@{}}
\toprule
\% of Tamil words & FineWeb2 & HPLT v2 & GlotCC \\
\midrule
SL + diaspora sites & 10.8 & 9.4 & 11.7 \\
\quad 95\% CI (sites) & 8.5--13.5 & 7.7--11.4 & 8.2--16.1 \\
\quad strict floor & 7.6 & 4.7 & 6.9 \\
\quad unconfirmed left out & 8.0 & 5.6 & 7.2 \\
\quad \texttt{.lk} domains only & 1.8 & 0.9 & 1.5 \\
India-origin sites & 57.3 & 45.7 & 59.5 \\
\midrule
News / gov., \% of SL docs & 83 / 1.0 & 81 / 0.7 & 77 / 2.0 \\
\midrule
\multicolumn{4}{@{}l@{}}{Reference: Sri Lanka has $\leq$7\% of Tamil speakers.} \\
\bottomrule
\end{tabular}
\caption{Provenance of the Tamil subsets of three multilingual web corpora, as a share of
Tamil words (complete datasets, with words split on whitespace). The \emph{strict
floor} counts only \texttt{.lk} domains, registry entries and known outlets.
\emph{Unconfirmed left out}: see Appendix~\ref{app:audit}. Provenance is
not variety (\S\ref{sec:audit}).}
\label{tab:audit}
\end{table}

\paragraph{Proportional, but unlabelled.}
Sri Lankan and diaspora sites supply 9.4--11.7\% of Tamil words (strict
floor 4.7--7.6\%, Table~\ref{tab:audit}), and Indian sites 46--60\%. Without
the sites whose base the authors could not confirm later, mostly offline
ones, the share is 5.6--8.0\%. Sri
Lanka's three predominantly Tamil-speaking communities number at most 5.57M
people \citep{dcs2024census} (an upper bound, since the census records
ethnicity), about 7\% of Tamil speakers, since India's 2011 census alone
counts 69.0M \citep{censusindia2011language}. Sri Lankan web text is thus not
scarce relative to its speakers, although the web share also includes diaspora
sites. But no corpus labels it, about 80\% of it is news,
and the three corpora share few of its URLs (Appendix~\ref{app:audit}).
Provenance is also not variety: diaspora networks publish Indian entertainment
copy, and Sri Lankan outlets carry wire and translated copy. The share cannot
become a filter without a validated variety signal.

\begin{figure}[t]
\centering
\includegraphics[width=\columnwidth]{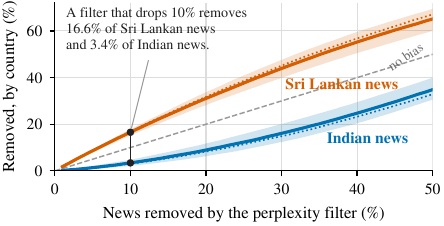}
\caption{A perplexity filter trained on Tamil Wikipedia removes Sri Lankan
news first (\eix{flt.n_sl} Sri Lankan, \eix{flt.n_in} Indian documents, equal
weight per country). Dashed: equal removal. Bands: 95\% intervals over
outlets. Dotted: documents of 100 to 300 words.}
\label{fig:e9-filter}
\end{figure}

\paragraph{Filters are part of the default.}
Tamil pipelines drop ``low-quality'' text with a language model of a
reference corpus, removing text of high perplexity, i.e.\ text the model finds
unlikely \citep{wenzek-etal-2020-ccnet,nguyen2023culturax,khan2024indicllmsuite},
or with per-language heuristics \citep{penedo2025fineweb2}. We re-implemented
both on \sltc\ news and on Indian news crawled under the same policy
(Appendix~\ref{app:corpus}), with our own 4-gram reference models. A perplexity filter trained on Tamil Wikipedia
removes more Sri Lankan than Indian news at every cut-off
(Figure~\ref{fig:e9-filter}). A filter that drops 10\% of a balanced pool
removes \eix{flt.all.sl10}\% of Sri Lankan news and \eix{flt.all.in10}\% of
Indian news, a ratio of \eix{flt.all.ratio10}, or \eix{flt.len.ratio10} when document
length is matched. At the CCNet, CulturaX and Sangraha cut-offs the ratio is
3.0--5.6$\times$, and 3.4--6.6$\times$ when names and the words of
\S\ref{sec:divergence} are masked. With a reference model of Indian news it
is 4.2--70$\times$ (Appendix~\ref{app:insights}).
FineWeb2's Tamil stop-word rule, whose list includes \ta{இந்திய} `Indian',
rejects 24\% of Sri Lankan and 5\% of Indian documents. The removed Sri Lankan
items we sampled were ordinary news reports. A filter tuned on the majority
variety thus discards the minority one as noise, and without a label nobody
notices.

\subsection{The \sltc\ corpus}
\label{sec:sltc}

\sltc\ keeps the provenance of every document (Table~\ref{tab:corpus}). Most
of it is news, grouped into strata by region, community or diaspora. It also
holds Hansard (the parliamentary record), legislation, Gazettes and
provincial-council pages, and religious, heritage, academic and literary text.
Collection honours robots.txt \citep{rfc9309} and AI-training opt-outs
\citep{longpre2024consent}. Processing (Appendix~\ref{app:corpus},
Figure~\ref{fig:e9-pipeline}) normalises encoding only. It drops non-content,
non-Tamil and garbled documents, registers of private persons and BBC
reposts, removes duplicates across sources \citep{lee-etal-2022-deduplicating}
and masks contact and identity numbers. We checked the quality of every
source and read samples from each. A source that failed a check was kept only
if reading showed that the cause was its content
(Appendix~\ref{app:qa}).

\textbf{Labels.} Strata are assigned per outlet. Each document also has a
\emph{label type}, which states what its Sri Lankan label claims.
\emph{Variety} (Sri Lankan Tamil writing) is assigned conservatively. The
outlet or author must be Sri Lankan and the text must not be a translation.
A news item must also be marked as about Sri Lanka, because world and Indian
news is often wire copy. All other items are
\emph{none} (Appendix~\ref{app:corpus}). Wikimedia pages selected by category
are \emph{topic}. Of the released words,
\sltcstat{label/variety/wpct}\% are \emph{variety}. The news strata hold
\sltcstat{newsstrata/wpct}\% of the words (\sltcstat{genre/news/wpct}\% from
sources whose genre is news, the rest from magazines, blogs and opinion sites).

\begin{table}[t]
\centering\footnotesize
\setlength{\tabcolsep}{1.4pt}
\begin{tabular}{@{}lrrrrrc@{}}
\toprule
Stratum & Src & Docs & M words & \%W & \%V & Tier \\
\midrule
\textit{News} & \textit{77} & \textit{1,788,204} & \textit{256.8} & \textit{86.8} & \textit{60} & \\
\quad National & 20 & 679,696 & 92.3 & 31.2 & 46 & G \\
\quad Northern & 11 & 225,848 & 29.8 & 10.1 & 63 & G \\
\quad Eastern & 7 & 130,489 & 16.7 & 5.7 & 84 & G \\
\quad Upcountry & 7 & 63,167 & 8.08 & 2.7 & 69 & G \\
\quad Muslim & 8 & 243,650 & 39.4 & 13.3 & 72 & G/U \\
\quad Diaspora-run & 24 & 445,354 & 70.5 & 23.8 & 65 & G \\
\addlinespace[2pt]
Official & 9 & 45,571 & 28.2 & 9.5 & 26 & O/U \\
\addlinespace[2pt]
\textit{Other} & \textit{33} & \textit{34,160} & \textit{10.9} & \textit{3.7} & \textit{63} & \\
\quad Religious orgs. & 6 & 6,012 & 1.04 & 0.4 & 100 & G \\
\quad Cultural heritage & 9 & 8,952 & 2.20 & 0.7 & 41 & G \\
\quad Academic & 8 & 574 & 1.90 & 0.6 & 100 & O/G \\
\quad Wikimedia (topic) & 4 & 7,891 & 1.48 & 0.5 & 0 & O \\
\quad Public-domain & 5 & 10,681 & 3.45 & 1.2 & 70 & O/G \\
\quad Author-released & 2 & 50 & 0.88 & 0.3 & 78 & O/G \\
\midrule
Total & 119 & 1,867,935 & 295.9 & 100 & 57 & \\
\bottomrule
\end{tabular}
\caption{Released SLTC. Src = sources; \%W = share of words; \%V = share of the row's words labelled \emph{variety}; Tier: O open, G gated research, U undecided. One source (Project Madurai) has books in two rows, public-domain and author-released, so the \emph{Other} rows sum to one more than their subtotal.}
\label{tab:corpus}
\end{table}

\paragraph{What \sltc\ adds.}
Hosts found in FineWeb2, HPLT~v2 or GlotCC supply
\eix{nov.host_present_words_pct}\% of \sltc\ words, yet
\eix{nov.new_words_pct}\% of the words are at URLs that none of the three
holds. A lower bound that ignores URL paths is \eix{nov.lb_words_pct}\%. Regional
outlets also add local coverage: most district mentions in Northern and
Eastern outlets name the North and East (Appendix~\ref{app:insights}).

\paragraph{What others can use.}
The release is Parquet with a datasheet \citep{gebru2021datasheets} and a
data statement \citep{bender-friedman-2018-data} (Appendix~\ref{app:corpus}).
The \emph{open} tier (\sltcstat{tier/open/wpct}\% of words) holds official,
public-domain and CC-licensed text. The \emph{gated research} tier
(\sltcstat{tier/gated_research/wpct}\%) holds news and modern literature for
non-commercial research, with access by agreement and takedown on request.
The tiers are our own conservative reading of each source's rights, not legal
advice.

\subsection{Indian comparison sample and matching}
\label{sec:insample}

The Indian side combines our crawls of Indian outlets, made under the same
policy, with outlet- and date-labelled Varta articles
\citep{aralikatte2023varta}. We merge outlets with a common owner into
\emph{outlet groups} (\eg all Dinamani editions), which are never split
between training and test (Appendix~\ref{app:corpus}). A pre-registered topic
rule keeps Sri Lankan documents with the \emph{variety} label and removes
Indian items on world news, Sri Lanka or cinema (Appendix~\ref{app:controls}).
From the resulting pool of 115,946 documents, we match clean, deduplicated
news, 200 documents per country and year (2019--2026), and mask entities. This
gives 1,600 documents per side (5,035 passages) from 41 Sri Lankan and 38
Indian groups.

\section{Modest Globally, Near-Categorical Locally}
\label{sec:divergence}

\paragraph{Designs and measures.}
Divergence depends on sample size, outlet pooling and period, so we compare
the cross-country value only with within-country values computed the same way
\citep{kilgarriff2001comparing}. Our primary \emph{pairwise comparison}
compares every pair of outlet groups at a fixed number of words, with periods
matched per pair. Bootstrap intervals resample outlet groups, and
permutation tests shuffle country labels over groups (Holm-corrected). On
entity-masked text
(Appendix~\ref{app:divergence}) we measure Jensen--Shannon divergence (JSD), a
symmetric distance between frequency distributions, of words and character 3-
and 5-grams, and the out-of-vocabulary (OOV) rate, the share of one sample's
words absent from the other.

\paragraph{Same-referent concepts.}
Distributional measures mix language with referents: Sri Lankan news mentions
provinces and a president, Indian news states and chief ministers. To isolate
variety, we use \emph{same-referent concepts}, things that are the same in
both countries where only the word differs (Table~\ref{tab:concepts}).
One-state institutions (\ta{மாகாண சபை} `provincial council') and borderline
items (\ta{ஜனாதிபதி} `president') go to a referent list masked in
\S\ref{sec:controls}. An outlet group's \emph{SL-form rate} is the
share of a concept's occurrences in the Sri Lankan form. A mixed-effects
logistic regression with a random intercept per group gives the rate of a
typical outlet. Six concepts were listed before any data were inspected, and
eight were added after inspection of a development sample.

\begin{table}[t]
\centering\scriptsize
\setlength{\tabcolsep}{2.5pt}
\begin{tabular}{@{}lllc@{}}
\toprule
Concept & Sri Lankan & Indian & SL/IN \\
\midrule
police$^*$ & \ta{பொலிஸ்} & \ta{போலீஸ்}/\ta{காவல்துறை} & .96/.00 \\
hospital$^*$ & \ta{வைத்தியசாலை} & \ta{மருத்துவமனை} & .91/.00 \\
school$^*$ & \ta{பாடசாலை} & \ta{பள்ளி} & .98/.00 \\
rupee$^*$ & \ta{ரூபா} & \ta{ரூபாய்}/\ta{ரூ} & .66/.00 \\
journalist$^*$ & \ta{ஊடகவியலாளர்} & \ta{செய்தியாளர்} & .85/.02 \\
Toronto$^*$ & \ta{ரொறன்ரோ} & \ta{டொராண்டோ} & too rare \\
date & \ta{திகதி} & \ta{தேதி} & .99/.00 \\
government & \ta{அரசாங்கம்} & \ta{அரசு} & .86/.02 \\
lawyer & \ta{சட்டத்தரணி} & \ta{வழக்கறிஞர்} & .98/.00 \\
doctor & \ta{வைத்தியர்} & \ta{மருத்துவர்} & .78/.00 \\
patient & \ta{நோயாளர்} & \ta{நோயாளி} & .59/.00 \\
commission & \ta{ஆணைக்குழு} & \ta{ஆணையம்} & .97/.00 \\
lakh & \ta{இலட்சம்} & \ta{லட்சம்} & .75/.02 \\
officer & \ta{உத்தியோகத்தர்} & \ta{அதிகாரி} & .23/.00 \\
\bottomrule
\end{tabular}
\caption{Same-referent concepts: one meaning, a Sri Lankan and an Indian
word (inflected forms matched by prefix). \emph{SL/IN}: SL-form rate (share of
occurrences in the Sri Lankan form) of a typical Sri Lankan and a typical
Indian outlet group (mixed-effects model). $^*$: listed before any data were inspected.}
\label{tab:concepts}
\end{table}

\paragraph{Results: modest globally.}
Sri Lankan--Indian divergence exceeds Indian--Indian divergence on every
measure (pairwise comparison, Figure~\ref{fig:divergence-detail}a). The factor
is 1.28 for word JSD, 1.60 for character 3-grams and 1.30 for OOV (intervals
in Appendix~\ref{app:divergence}), and permutation tests reject equality on
every measure (Holm $p=0.015$). The excess is clear but modest. Against pairs of
Dinamani editions (one newsroom) the factor is 1.51, and the two countries'
baselines are close. A \emph{pooled comparison} splits each country's groups
into two halves of 19 groups and compares samples of 200,000 words, ten times
the pairwise sample. It gives 1.94, with all 40 replicates above 1, and stays above 1 without
masking (2.03) or without diaspora outlets (1.94). The ratio grows with sample size, because
divergence falls with sample size and the within-country floor falls faster.
At 3,549 words per side the pairwise value is 1.12 (an exploratory check,
Appendix~\ref{app:divergence}), so 1.28 belongs to the 20,000-word design. We
read it as a modest excess, not as a fixed size of the difference.

\paragraph{Results: near-categorical locally.}
The typical Sri Lankan outlet uses the Sri Lankan form at a rate of 0.75 or
more (to two decimals) for 10 of the 13 measured concepts, up to 0.99 for
\emph{date}. The
typical Indian outlet stays at or below 0.02 on every concept
(Table~\ref{tab:concepts}). The pre-registered concepts alone give 0.66--0.98
against $\leq$0.02. The split is therefore near-categorical for most
concepts, not for all. Three weak markers are mixed inside Sri Lankan news:
\emph{rupee} (0.66), \emph{patient} (0.59) and \emph{officer} (0.23). Keywords that
separate the countries across many outlets also include connectives and
reporting formulae, a register difference tested in \S\ref{sec:controls}.

\paragraph{Beyond a word list: conventions.}
Of 113 pre-declared features of spelling, vocabulary and morphology, 61 pass
a rule that requires significance across outlets, a margin over random
within-country halves and $\geq$80\% of each country's outlets on their own
side. Among them, the split recurs in four families of conventions
(Table~\ref{tab:profile}). Typical Sri Lankan outlets spell English loans with
\ta{ஒ} or \ta{எ} (\ta{ஒக்டோபர்} `October', \ta{பெப்ரவரி} `February'). They add a prosthetic
(word-initial) \ta{இ} before \ta{ர} or \ta{ல} (\ta{இராணுவம்} `army'). They
prefer Sanskrit-origin formal words (\ta{பரீட்சை} `exam') but Tamil coinages
over Hindustani loans (\ta{முறைப்பாடு} `complaint'). And they use the
present-tense marker \ta{-கின்ற-} and a nominaliser \ta{-மை}. Typical Indian
outlets rarely do. Each family keeps its direction in 2020--2022 with only our
own Indian crawls, and in Sri Lankan parliamentary, official and academic
text. Some expected differences do not hold, such as a higher rate of Grantha
letters (Appendix~\ref{app:profile}).
These conventions are known. We add their measurement per outlet, against
within-country baselines.

\section{Is It More than a Word List?}
\label{sec:controls}

\paragraph{Classifier, nulls and ladder.}
We train logistic regression on TF-IDF character 1--5-grams and word
1--2-grams of masked 40--120-word passages, test on unseen outlet groups and
report macro-F1 (mean F1 over the two countries) with group-bootstrap
intervals. Two \emph{nulls}, scores expected when country carries no signal,
calibrate the results: country labels permuted over groups, and
\emph{pseudo-countries}, random halves of one country's groups. Random splits,
which put one outlet in both training and test data, are not evidence:
outlet identity alone scores up to 0.96 on them
(Appendix~\ref{app:controls}). A \emph{control ladder}
removes one more source of signal per rung. \textbf{R0} is raw text. \textbf{R1}
masks entities (the main condition). \textbf{R2} also masks 34 referent and
institution patterns (\ta{ஜனாதிபதி}, \ta{மாகாண}, \ldots). \textbf{R3}
also maps both forms of every concept to one token. \textbf{R4} keeps only the 100
or 300 most frequent words \citep{stamatatos-2017-authorship}.
Diagnostic models use only the concept counts (\emph{lexicon-only}) or
everything else (\emph{lexicon-removed}). By pre-registered rule, a rung
\emph{survives} if its lower bound exceeds the maximum pseudo-country null and
its Holm-adjusted permutation $p<0.05$. The word-list explanation is rejected
if R3 survives and lexicon-only trails it by more than R3's interval width.

\paragraph{A topic-model pitfall and stronger controls.}
Balancing classes within topics is the standard remedy when a classifier
learns topic, not variety, but topics fitted on news absorb variety words:
a crime topic splits into a \ta{பொலிஸார்} and a \ta{போலீஸார்} topic, one per
country's word for `police'. We therefore assign topics with a
\emph{variety-blind labeller}, trained only on Indian articles labelled by URL
section and applied to R3 text. It is valid only if its accuracy on held-out
Indian outlets is $\geq$0.8. Balancing on topics from non-negative matrix
factorisation (NMF) gives a lower bound. \emph{Event-matched pairs} hold
content fixed: a Sri Lankan and an Indian article on one event within two
days (Appendix~\ref{app:controls}), where a classifier trained without either
outlet must pick the Sri Lankan side.

\begin{figure}[t]
\centering
\includegraphics[width=\columnwidth]{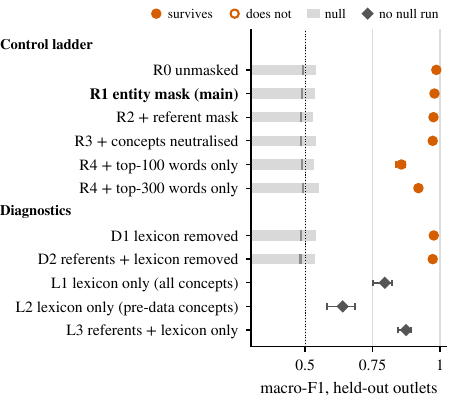}
\caption{Control ladder: macro-F1 on held-out outlet groups per rung (each
removes more signal) and diagnostic model, with 95\% outlet-group bootstrap
intervals. Compare each lower bound with the grey pseudo-country null (tick:
mean, end: maximum). Filled: the lower bound clears the null maximum.
Diamonds: count models without a null. From R1 to R3 the score barely
changes. 41 Sri Lankan and 38 Indian groups.}
\label{fig:ladder}
\end{figure}

\paragraph{Results.}
The main condition (R1) reaches 0.980 [0.972, 0.985], against a
pseudo-country null of 0.49 (maximum 0.54, Figure~\ref{fig:ladder}). Masking
referents and neutralising concepts costs 0.007 (R3 0.973 [0.965, 0.979]),
and the top 100 words alone reach 0.86. Lexicon-only reaches 0.80 with all
14 concepts (in 63\% of passages) and 0.64 with the pre-registered ones (five, as Toronto is too rare).
Lexicon-removed keeps 0.98. The word-list explanation is thus rejected for
both sets: lexicon-only trails R3 by 0.18, and R3's interval is 0.01 wide.
All 15 Holm-corrected tests pass ($p=0.015$). All scores come from the linear classifier. We did not
evaluate fine-tuned encoders.

\paragraph{Caveat: scores near ceiling.}
Scores this close to 1 may partly reflect topic and source format rather than
variety. Format is not the cause: without Varta, and with punctuation and
whitespace removed, R3 stays at 0.963
(Appendix~\ref{app:controls}). Topic remains open. Within COVID news alone R3
reaches 0.96, but the international subset is too small to read. Topic
controls do not settle this: NMF topics alone reach 0.91. Balancing
R1 on NMF topics leaves 0.966, and on the variety-blind labeller 0.979. But
the labeller fails its validity rule: one of the eight held-out Indian
groups reaches an accuracy of 0.72, below the required 0.8 (the other seven
reach 0.92--0.98). This range is therefore not validated. The event check is
underpowered: its rule requires 100 pairs confirmed by native speakers, and
none of the 219 automatic pairs was confirmed
(Appendix~\ref{app:controls}).

\paragraph{Within Sri Lanka.}
Copy translated from Sinhala or English desks could look like variety, but
Tamil-first local outlets, Colombo broadcasters and diaspora outlets have
similar SL-form rates (0.82, 0.70, 0.75, against Indian 0.016) and
overlapping rates of translation formulae, set phrases that may mark
translated copy. A translated broadcaster style (\emph{translationese}) is
thus not supported. With 2 broadcaster groups and 24 of
41 Sri Lankan groups in no tier, this is descriptive
(Appendix~\ref{app:controls}). \emph{Police} varies most by outlet: Hiru
Tamil, IBC Tamil and Global Tamil News mostly write the Indian
\ta{காவல்துறை}, while most other groups write \ta{பொலிஸ்} in $\geq$82\% of
cases. A pooled classifier hides such choices.

\section{Three Tools Trained on \sltc}
\label{sec:tools}

A labelled corpus also lets us build tools that treat Sri Lankan forms as
normal Tamil. We release a tokenizer, a spell checker and a word completer
trained on \sltc. Each is one Tamil tool with no variety switch. It
learns from Sri Lankan text, accepts Indian spellings and is tested on outlets
of both countries that it never saw (Table~\ref{tab:tools},
Appendix~\ref{app:tools}). All three train and run on a laptop CPU.

\begin{table}[t]
\centering\footnotesize
\setlength{\tabcolsep}{2.4pt}
\begin{tabular}{@{}llcc@{}}
\toprule
Tool and measure & System & SL & IN \\
\midrule
Tokenizer & \sltc\ 48k (ours) & \textbf{1.72} & 1.63 \\
\quad tokens per word $\downarrow$ & Agaram (64k) & 1.77 & \textbf{1.56} \\
 & IndicBERT v2 & 1.81 & 1.58 \\
 & Llama-3.1 & 12.98 & 12.06 \\
\midrule
Spell checker & \sltc\ (ours) & \textbf{0.80} & \textbf{0.84} \\
\quad correction $F_{0.5}$ $\uparrow$ & Dictionary & 0.59 & 0.62 \\
\midrule
Word completer & \sltc\ (ours, 28 MB) & \textbf{51.9} & 42.2 \\
\quad keystrokes saved, \% $\uparrow$ & Frequency list & 40.8 & 35.0 \\
 & Indian-trained & 31.7 & \textbf{44.8} \\
\bottomrule
\end{tabular}
\caption{The three tools and reference systems on held-out Sri Lankan (SL)
and Indian (IN) outlets (arrows show the better direction, bold the best per tool).
Tokenizer values are means over outlet groups. Completer values are for news,
with three suggestions. Our tools are trained on \sltc. The spell checker's word list also counts
word forms from Indian text, so that it accepts Indian spellings. Reference
systems are described in Appendix~\ref{app:tools}.}
\label{tab:tools}
\end{table}

The \textbf{tokenizer} is a unigram model with 48k pieces
\citep{kudo-2018-subword}. It never splits inside an \emph{akshara} (a
consonant with its vowel sign), whereas 15 reference tokenizers do so at
3.8--47.6\% of their boundaries. It needs fewer tokens per word on Sri Lankan
text than all of them. On Indian news, however, two tokenizers trained on
Indian text are 3--4\% shorter. On a smaller held-out set of nine Sri Lankan
groups with few news outlets, our tokenizer and Agaram do not differ, so the
Sri Lankan gain is small.

The \textbf{spell checker} combines repair rules, a word list of 1.33M forms
and a bigram model. On test sentences with one generated error each, it beats a frequency dictionary built from the same text
on both countries and leaves 93.8\% of correct sentences unchanged. When it flags an error, its first suggestion is right in 98\% of
cases. But it misses 31\% of errors, corrects only about half of the errors
that produce another existing word, and is weaker than the dictionary on
\ta{ல}/\ta{ள}/\ta{ழ}-type confusions.

The \textbf{word completer} is a 28~MB trigram model that shows three
suggestions per keystroke. In simulated typing \citep{trnka-mccoy-2008-evaluating}, it saves 52\% of keystrokes on Sri Lankan news,
against 41\% for a frequency list, but only 38\% outside news. With equal
training text (3.25M words), a model trained on Sri Lankan news saves 47\% on
Sri Lankan news, and one trained on Indian news saves 32\%. On Indian news the
order reverses (37\% against 45\%), and the Indian-trained model even beats
our full model, which has 39 times more training text (45\% against 42\%).

\section{Discussion and Conclusion}
\label{sec:discussion}

\paragraph{What the difference is.}
Overall, Sri Lankan and Indian Tamil news differ modestly (word divergence
1.3 times that within a country), yet most same-referent terms and four
conventions separate the countries' outlets with little overlap. A short, verifiable
list measures this concentrated difference per outlet, and these forms are
where a model's default would show. The gap is
closing slowly, if at all. Only one of six conventions drifts toward Indian usage
in every variant of the analysis, and it stays far from the Indian
level (Appendix~\ref{app:insights}).

\paragraph{Proportion is not representation.}
Under one language code, each concept's majority form dominates its
occurrences, so a model trained on such data could learn Indian forms as
Tamil even inside Sri Lankan sentences. Whether language
models reproduce the Indian-Tamil default, and whether variety labels or more
Sri Lankan text would shift it, is left to future work, with the concept pairs of \S\ref{sec:divergence} as test items.

\paragraph{Implications.}
Corpus builders can record provenance and variety and test quality filters
for variety bias. \sltc's labels allow this for Tamil. Benchmarks for
``Tamil'' should state their variety. Word lists need checking against text:
only 48 of 139 Sri Lankan usages in Wiktionary occur in our news.

\paragraph{Conclusion.}
Sri Lankan Tamil is present in Tamil web data in about its speakers' share,
but no corpus labels it, and the quality filters we re-implemented remove
it several times as often as Indian news. Against Indian Tamil, the difference
is modest globally but near-categorical locally. \sltc, its labels and its three
tools make this difference visible and measurable.

\section*{Limitations}

Our analyses cover edited news from 2019--2026, so colloquial writing,
literature and speech are outside our claims. \sltc\ is not a balanced sample
of Sri Lankan Tamil writing: the news strata hold
\sltcstat{newsstrata/wpct}\% of its words, the Eastern, Upcountry and Muslim
strata rest on few outlets, and sources that opt out of AI training or require
permission are absent. Results within Sri Lanka are therefore descriptive.
The \emph{variety} label is conservative and assigned largely per outlet, so
some Sri Lankan items lose it and some Indian-written items may keep it.
Classifier scores near ceiling may partly reflect topic and source format
rather than variety, and neither our topic labeller nor the event check
separates the two (\S\ref{sec:controls}). The concept pairs, convention
features, referent and masking lists, outlet tiers and site labels were
drafted with model assistance and checked by the authors, who are native
speakers of Sri Lankan Tamil. The check came after the confirmatory analysis,
was not blind and used no independent annotators. The lists were not changed
after it, and its disagreements are reported in
Appendix~\ref{app:controls}. In the web audit, the authors could not confirm
where 157 of the 260 checked Sri Lankan and diaspora sites are run, mostly
because the sites are offline. Without them the share of Sri Lankan text is
5.6--8.0\%, not 9--12\% (Appendix~\ref{app:audit}). The event pairs and the
spell checker's test items were not checked. Human variety judgements of
held-out passages, in the manner of DSL-TL \citep{zampieri2023dsltl}, would
strengthen the results. Finally, the filter comparison uses our own 4-gram
reference models, not the original pipelines' models. It shows that such
filters can be biased, not the removal rates of those pipelines.

\section*{Ethical Considerations}

\paragraph{Collection.}
Crawling honoured robots.txt (matched as RFC~9309 specifies) and
AI-training opt-out signals, used an honest user agent and conservative
request rates,
and never circumvented blocks, logins, paywalls or bot challenges. The
crawler pauses a source after five refusals in a row. One outlet refused our
crawler, answered a single test request a day later, and refused again once
crawling resumed at a lower rate. We then stopped for good. A second outlet put up a bot
challenge and was dropped as well. No page of either outlet is in the
release. Outlets that opt out of AI training
\citep{longpre2024consent} were not collected. Indian comparison text is not
redistributed. We use it for measurement, and the spell checker counts its
word forms so that it accepts Indian spellings.

\paragraph{Rights and release.}
News text belongs to its publishers, and we did not obtain their permission.
We found no terms-of-use page for 93 of the 119 released sources. For these
we relied on robots.txt and opt-out signals, and we do not read silence as
consent. News is therefore released only in a gated research tier
(non-commercial research, no redistribution, takedown on request). Sri
Lanka's Intellectual Property Act, No.~36 of 2003, excludes official texts and
their official translations from copyright (section~8) and names research
among the purposes of fair use (section~11). We know of no text-and-data-mining
exception or case law in Sri Lanka that says whether a research corpus is
fair use, and we do not claim that it is. The open tier holds official texts,
public-domain books and CC~BY-SA text. The tiers are our own conservative
reading. They are not legal advice, and we have not obtained a legal opinion.
Reposts of BBC Tamil items are excluded, since BBC's terms forbid dataset
creation. A rights holder can have text removed by writing to the first
author.

\paragraph{Personal data.}
E-mail addresses, phone, national identity and bank
account numbers are masked (Appendix~\ref{app:corpus}). Gazette registers of
private persons are excluded from every tier rather than masked
(\sltcstat{rule/privacy_register/wordsM}M words). These are land-title
determinations with owners' names, identity numbers and home addresses,
land-acquisition claimant lists and other identity-number lists. Death notices of
private persons that our rules found are excluded as well. Names in news and parliamentary records
are not masked. News covers crime, detention and missing persons, and
remembrance notices name private families. The corpus therefore holds
personal data, some of it sensitive, about people who were not asked. We
limit the risk in four ways. News is released only in the gated research
tier, and every access request is approved by hand. The access terms
forbid identifying, profiling or contacting the people named and reversing
the masking. We release no author metadata. And anyone named in a document
can have it removed by writing to the first author. The removal then applies
to every later release, and recipients must delete their copies. The work
had no ethics-board review, and we have not asked Sri Lanka's Data Protection
Authority for guidance. Sri Lanka's Personal Data Protection Act, No.~9 of
2022, is coming into force in stages, and we expect it to apply to this
corpus. Recipients must also meet the data-protection law of their own
country.

\paragraph{Sensitive content.}
The corpus reproduces what its sources published. This includes reporting,
statements and commemoration that concern the war, armed groups and political
violence, and some of this material may be restricted in some countries. We
keep it as part of the published record. A metadata column marks the
documents we could identify, so that users can filter them, and these are
never in the open tier. Inclusion is not an endorsement. Users are
responsible for handling it lawfully where they work.

\paragraph{Dual use.}
A variety discriminator could be used to infer an
author's national or community background \citep{hovy-spruit-2016-social}.
The risk is real in a post-conflict setting, where Tamil journalists and
activists report surveillance. We use the classifier only for corpus-level
measurement and do not release it. We do not evaluate it on social media or
user text, and we release no author metadata. We do not treat ``Sri Lankan
Tamil'' as one community, and we report its strata separately.

\paragraph{Both communities.}
We describe Sri Lankan and Indian Tamil as two
written standards. Neither is treated as the norm or as an error of the other.
Our goal is that Sri Lankan usage is represented and identifiable. We do not
aim to filter Indian Tamil out of anything. Sri Lankan Tamil itself is plural:
Northern, Eastern, Upcountry (Malaiyaha) and Muslim writers, and the diaspora,
are reported as separate strata, and their labels come from the outlets' own
descriptions.

\paragraph{Annotators.}
No annotators were recruited. The authors, who are native speakers of Sri
Lankan Tamil, checked the word lists and the outlet and site labels
themselves, from their own knowledge and against published Sri Lankan and
Indian sources. They did so after the confirmatory analysis. The check was
not blind and has no agreement score, and Indian forms were checked against
Indian sources, not by Indian speakers.

\paragraph{Use of AI assistants.}
We used AI assistants to help write code, to draft candidate lists (concepts,
referents, gazetteer, outlet tiers and site labels) under the authors'
guidance and suggestions, to read samples in the
corpus quality audit, and to polish the wording of the paper. The
authors designed the study and directed the analyses, and take full
responsibility for the paper and its claims.

\appendix
\renewcommand{\topfraction}{0.9}\renewcommand{\dbltopfraction}{0.9}
\renewcommand{\textfraction}{0.07}\renewcommand{\floatpagefraction}{0.6}
\renewcommand{\dblfloatpagefraction}{0.6}\setcounter{totalnumber}{6}\setcounter{dbltopnumber}{3}

\section{SLTC Construction}
\label{app:corpus}

This appendix describes how \sltc\ is collected, cleaned, labelled and
released, and how the Indian comparison sample is built.

\paragraph{Source registry.} Every source has a registry entry with its
stratum, community, region, genre, the evidence for its label (\eg an outlet's
about page for diaspora status), its robots and opt-out check, and its release
tier. A source contributes no text if its robots file or its pages signal an
AI-training opt-out, if terms that we found forbid dataset use, if it blocks
automated clients or if it requires permission. Most outlets publish no terms
of use, so in most cases the check rests on robots.txt and opt-out signals. Of
the Sri Lankan registry entries, \sltcstat{registry/notreleased} hold no
collected documents (\sltcstat{registry/permissionrequired} require permission,
\sltcstat{registry/blocked} are blocked, \sltcstat{registry/excluded} are
excluded, \sltcstat{registry/unreachable} are unreachable and
\sltcstat{registry/pilot} were registered for a trial that was not run or
gave no text). Other sources have documents but none in the release
(Table~\ref{tab:attrition}). A source that
reposts BBC Tamil items is excluded as a whole, because BBC's terms forbid
dataset creation.

\paragraph{Crawling and extraction.} The crawler sends one request at a time
per host, at least 2\,s apart, and matches robots rules as RFC~9309 specifies
\citep{rfc9309}. Five refusals in a row pause a source, and pages fetched
from a source that later blocked the crawler are not released
(Table~\ref{tab:attrition}). Raw responses are stored as WARC records \citep{iso28500},
so extraction can be repeated from the raw pages. The default extractor is trafilatura
\citep{barbaresi-2021-trafilatura} with per-source rules. In some outlets it
drops lead paragraphs held as bare text nodes (up to 44\% of articles in one
outlet). For these outlets the body is taken from a verified article
container instead, which bounds lead loss at 2\% per outlet. Per-source rules
remove templates only at the start or end of a document (footers, view
counters, share widgets), and a title repeated as the first or last line is
removed. Character encodings are decoded explicitly and recorded.

\paragraph{Dates.} Each date records its basis: a page date, else the sitemap
date, else a date in the URL. A page date shared by $\geq$25\% of a source's
documents is treated as a template value. As a last resort, a date is
interpolated from the article id when the leave-one-out error is at most 31
days.

\paragraph{Normalisation and PDFs.} Normalisation changes encoding only:
Unicode NFC, removal of invisible characters and whitespace, and a repair of
one outlet's invalid vowel-sign-plus-virama sequence (\ta{ா்} written for
\ta{ர்}). Spelling, Grantha letters and code-mixing are kept. Official PDFs in
legacy Tamil fonts are converted to Unicode. Scanned books use the Internet
Archive OCR. They are flagged noisy above an orthography error rate of 0.025
and rejected when over half of their Tamil tokens are fragments.

\paragraph{Labels.} Strata, community and region are assigned per outlet.
\emph{Strata} are the subsets of the corpus that we report separately: news
by region, community or diaspora, official text, and smaller non-news strata
(Table~\ref{tab:corpus}). Each document also has a \emph{label type}, which
states what its Sri Lankan label claims: \emph{variety} (Sri Lankan Tamil
writing), \emph{topic} (about Sri Lanka), \emph{lexicon} or \emph{none}. The
label type is set by rules applied in order, and the reason is stored with
it. Dictionary entries are \emph{lexicon}. Translations (\eg Acts,
Bills and Gazettes translated from Sinhala, or a book with a translation
marker in its front matter) are \emph{none}, as are Hansard written questions
and tabled answers, which are printed in Tamil translation. Explicit
per-document labels from a source are kept (\eg Indian-affiliated authors in
Sri Lankan journals). News, opinion and blog items are \emph{variety} only
when a topic signal marks them as about Sri Lanka, else \emph{none}. The
signal is a section, a URL path, or word-initial Sri Lankan place,
institution and party terms, each rare in the Indian sample. Wikimedia pages
selected by category are \emph{topic}. The news rule is conservative. Of 30
``unclear'' items we read, 18 were Sri Lankan items without a keyword cue, and
these lose the label.

\paragraph{Filters.} Table~\ref{tab:attrition} lists the release filters in
order, and the first matching rule is recorded. Thresholds sit in empty gaps of
the measured histograms and were checked by reading drops and keeps near each
threshold (Appendix~\ref{app:qa}).
(1)~\emph{Registers of private persons}: Gazette land-title determinations and
settlement orders, land-acquisition lists naming $\geq$2 private claimants,
and other Gazette lists with $\geq$3 national identity card numbers (NICs).
(2)~\emph{BBC Tamil reposts} in news, found by caption, credit, URL and
attribution markers (79 of 79 sampled matches were BBC-derived).
(3)~\emph{Non-content}: contact directories and cards, navigation stubs and
teaser listings, daily horoscopes (news about astrologers is kept) and Hansard
procedural fragments.
(4)~\emph{Language}: GlotLID v4 \citep{kargaran-etal-2023-glotlid} on the
middle 1,000 characters. A document is dropped when the top label is not
Tamil-script with $p\geq0.5$ \emph{and} under 30\% of its letters are Tamil.
(5)~\emph{Quality}: a low Tamil share ($<$0.5, unless the main body is
$\geq$0.5 Tamil with $\geq$30 Tamil words) and garbled encodings, detected by
unassigned code points, impossible Tamil sequences, a low lexicon hit rate for
PDF text, and glyph-decoding garbage (foreign-script characters attached to
Tamil letters in $>$10\% of Tamil tokens).
(6)~\emph{Minimum length}: 5 words, or 20 for news, except complete
10--19-word news briefs.

\begin{table}[t]
\centering\footnotesize
\setlength{\tabcolsep}{3pt}
\begin{tabular}{@{}lrr@{}}
\toprule
Rule (applied in order) & Docs & M words \\
\midrule
In scope & 2,523,316 & 417.2 \\
Source status & $-$157,056 & $-$26.0 \\
\quad\textit{blocked} & 146,429 & 21.5 \\
\quad\textit{trial crawl} & 2,486 & 2.83 \\
\quad\textit{excluded} & 4,576 & 0.85 \\
\quad\textit{permission required} & 3,565 & 0.79 \\
Held sources & $-$35,740 & $-$4.18 \\
Held after QA failure & $-$489 & $-$0.17 \\
Takedown list & 0 & 0.00 \\
Registers of private persons & $-$7,220 & $-$26.6 \\
\quad\textit{land-title registers} & 6,026 & 24.2 \\
\quad\textit{land-acquisition claimants} & 602 & 2.25 \\
\quad\textit{lists with $\geq$3 NICs} & 11 & 0.07 \\
\quad\textit{obituary} & 581 & 0.05 \\
BBC Tamil reposts & $-$2,033 & $-$0.72 \\
Topic-only exclusions & $-$10 & $-$0.02 \\
Non-content pages & $-$135,244 & $-$4.79 \\
\quad\textit{horoscopes} & 6,930 & 2.61 \\
\quad\textit{Hansard front matter} & 1,647 & 1.44 \\
\quad\textit{Hansard procedural fragments} & 126,602 & 0.72 \\
\quad\textit{contact directories} & 51 & 0.01 \\
\quad\textit{teaser listings} & 9 & 0.01 \\
\quad\textit{contact cards} & 5 & 0.00 \\
Not Tamil (language ID) & $-$6,947 & $-$3.27 \\
Quality (garbled, low Tamil) & $-$2,900 & $-$4.35 \\
\quad\textit{OCR garbage} & 2 & 1.45 \\
\quad\textit{ocr confusion} & 33 & 0.96 \\
\quad\textit{foreign-script garbage} & 284 & 0.53 \\
\quad\textit{garbled (ingest)} & 1,053 & 0.53 \\
\quad\textit{invalid Tamil sequences} & 174 & 0.42 \\
\quad\textit{low Tamil share} & 1,219 & 0.23 \\
\quad\textit{unassigned code points} & 6 & 0.11 \\
\quad\textit{lexicon hit rate (PDF)} & 25 & 0.11 \\
\quad\textit{mojibake} & 5 & 0.01 \\
\quad\textit{legacy font} & 8 & 0.00 \\
\quad\textit{low Tamil share, short} & 91 & 0.00 \\
Minimum length & $-$6,354 & $-$0.06 \\
Duplicates & $-$301,388 & $-$50.8 \\
\quad\textit{near (MinHash, verified)} & 172,870 & 33.4 \\
\quad\textit{exact} & 100,238 & 12.1 \\
\quad\textit{containment} & 28,279 & 5.33 \\
\quad\textit{work} & 1 & 0.00 \\
\midrule
Released & 1,867,935 & 295.9 \\
\bottomrule
\end{tabular}
\caption{Documents and words removed by each release filter, applied in order (the first matching rule is recorded, and sub-rows give the recorded reason). The word column sums to 0.31M less than the in-scope total. These words were cut inside released documents: boilerplate lines at page edges, photo and reporter credits, and trailing English or Sinhala copies of an article.}
\label{tab:attrition}
\end{table}

\paragraph{Deduplication.} Exact duplicates share the SHA-1 hash of the
normalised text. Near duplicates are found with MinHash
\citep{broder1997resemblance} over word 5-grams, with 128 permutations. The
signatures are grouped by banded locality-sensitive hashing (LSH,
\citealp{indyk1998ann}) into \sltcstat{dedup/bands} bands of
\sltcstat{dedup/rows} rows, a setting that proposes a pair with Jaccard
similarity 0.8 with probability 0.998. Candidates are verified by the
\sltcstat{dedup/verify} Jaccard of the shingle sets at $\geq$0.8, the threshold
of HPLT~v2 \citep{burchell2025hplt}, and clustered by union-find. In each cluster, the kept
representative is chosen by source preference (an enacted Act over its Bill),
then stratum priority (official, heritage, literature and religion first, and
among news, Northern, Eastern, Upcountry and Muslim outlets before national
and diaspora ones), then earliest date and length. In a precision check of
\sltcstat{dedup/audit/pairs} near duplicates against their representatives,
the mean true Jaccard is \sltcstat{dedup/audit/mean} (minimum
\sltcstat{dedup/audit/min}). A document is also a \emph{containment}
duplicate if at least 80\% of it is covered by 32-word spans of a
better-ranked kept document \citep[cf.\ the 0.8 rule of][]{li2024dclm}
(\sltcstat{reason/duplicate/containment/docs} documents,
\sltcstat{reason/duplicate/containment/wordsM}M words). Clusters record their
size and number of sources, so syndication stays visible
(\sltcstat{dedup/crossclusters} cross-source clusters). Near duplicates of the
Indian comparison sample (\sltcstat{dedup/inoverlap} matches) are flagged and
excluded from the variety analyses.

\paragraph{Relation to pretraining pipelines.} Deduplication follows
web-scale practice \citep{lee-etal-2022-deduplicating,penedo2024fineweb}, and
sources are admitted one by one, as in IndicCorp and Sangraha Verified
\citep{doddapaneni-etal-2023-towards,khan2024indicllmsuite}. We do \emph{not}
use the reference-based quality filters of CCNet, CulturaX and Sangraha
\citep{wenzek-etal-2020-ccnet,nguyen2023culturax,khan2024indicllmsuite} or
FineWeb2's per-language heuristics, because on our data they remove Sri Lankan
news far more often than Indian news (\S\ref{sec:audit},
Appendix~\ref{app:insights}). With the Indian-news reference model, removal
rises with the share of Sri Lankan word forms, from 60\% of Sri Lankan news in
the lowest bin to 93\% in the highest. The FineWeb2 stop-word list includes
\ta{இந்திய} `Indian', which occurs in 7\% of Sri Lankan and 53\% of Indian
news documents. The stop-word rule rejects 24.3\% of Sri Lankan and 5.2\% of
Indian news documents, and FineWeb2's full rule set rejects 34\% and 23\%. Word-list adult filters \citep{raffel2020c4} would remove
5.5\% of our words, with no adult content among 20 sampled hits (mostly crime
reporting and health items, \citealp[cf.][]{dodge-etal-2021-documenting}).

\paragraph{Personal data.} E-mail addresses, phone numbers, national identity
numbers and bank account numbers are replaced by type tokens. Phone patterns
cover Sri Lankan and international formats. Identity-number patterns cover
the old and new formats and are checked against the date they encode. Account
numbers are masked only after an account cue. Numbers are not masked in documents dated before
1970, where OCR digit noise dominates. In all, \sltcstat{pii/email} e-mail
addresses, \sltcstat{pii/phone} phone numbers, \sltcstat{pii/nic} identity
numbers and \sltcstat{pii/account} account numbers are masked. Names are not
masked (see Ethical Considerations).

\paragraph{Release format.} The release is Parquet, partitioned by rights tier
and stratum. Each document carries its URL, date and date basis, stratum,
community, region, label type and its basis, translation source, quality
flags, duplicate-cluster and syndication counts, and its tier. Tiers are set
per document from the source's rights evidence (\S\ref{sec:sltc}):
\emph{open} for official texts excluded from copyright by Sri Lanka's IP Act
s.8(b), public-domain books and CC-licensed text; \emph{gated research} for
news, religious and modern literary text; and \emph{undecided} where the
rights evidence is not conclusive. Indian comparison text is not part of the
release. For tokenizers and pretraining, users can select
\emph{variety} documents, cap syndicated clusters and reweight strata.
Table~\ref{tab:sources} lists the released sources.

\begin{table*}[t]
\centering\scriptsize
\setlength{\tabcolsep}{3pt}
\begin{tabular}{@{}llrrc@{\hspace{14pt}}llrrc@{}}
\toprule
Source id & Stratum & Docs & M words & QA & Source id & Stratum & Docs & M words & QA \\
\midrule
\texttt{virakesari} & national & 209,236 & 34.8 & P & \texttt{ilakku} & diaspora & 12,922 & 2.61 & P \\
\texttt{hiru\_tamil} & national & 183,290 & 14.3 & W & \texttt{sarawanan\_net} & diaspora & 1,913 & 1.74 & F \\
\texttt{ada\_derana\_tamil} & national & 66,357 & 9.15 & P & \texttt{vanakkamlondon} & diaspora & 12,830 & 1.63 & W \\
\texttt{akkinikkunchu} & national & 29,699 & 7.25 & W & \texttt{kalaiyagam\_blog} & diaspora & 1,602 & 1.10 & W \\
\texttt{ceylonmirror} & national & 43,458 & 6.34 & P & \texttt{tamilarangam\_blog} & diaspora & 1,740 & 1.10 & W \\
\texttt{ilankainet} & national & 24,172 & 4.12 & P & \texttt{oodaru} & diaspora & 2,132 & 1.00 & F \\
\texttt{samakalam} & national & 32,846 & 4.08 & W & \texttt{sankathi24} & diaspora & 4,230 & 0.83 & W \\
\texttt{minnal24} & national & 40,815 & 3.87 & P & \texttt{djthamilan\_blog} & diaspora & 939 & 0.66 & F \\
\texttt{vivasaayi} & national & 10,481 & 2.00 & P & \texttt{noelnadesan} & diaspora & 518 & 0.42 & W \\
\texttt{maatram} & national & 1,683 & 1.53 & P & \texttt{thayagam} & diaspora & 471 & 0.41 & W \\
\texttt{thattungal} & national & 8,143 & 0.96 & W & \texttt{dantamil\_blog} & diaspora & 363 & 0.30 & W \\
\texttt{oruvan} & national & 5,654 & 0.68 & P & \texttt{arunmozhivarman} & diaspora & 280 & 0.27 & F \\
\texttt{uyirpu} & national & 2,317 & 0.61 & W & \texttt{lankasri} & diaspora & 962 & 0.12 & W \\
\texttt{mukadu} & national & 4,187 & 0.56 & P & \texttt{canadauthayan} & diaspora & 89 & 0.02 & W \\
\texttt{tamilceylon} & national & 4,673 & 0.43 & W & \texttt{hindutemple\_nl} & diaspora & 13 & 0.01 & F \\
\texttt{tamilnewsking} & national & 3,963 & 0.38 & P & \texttt{ammankovil\_ch} & diaspora & 1 & 0.00 & P \\
\texttt{meiveli} & national & 1,861 & 0.36 & P & \texttt{lk\_gazettes} & official & 9,599 & 16.5 & W \\
\texttt{puthusudar} & national & 2,423 & 0.33 & P & \texttt{lk\_hansard\_parl} & official & 23,480 & 5.77 & W \\
\texttt{kathiravan} & national & 2,245 & 0.33 & P & \texttt{lk\_hansard} & official & 7,003 & 1.72 & W \\
\texttt{lankanewsweb\_tamil} & national & 2,193 & 0.25 & W & \texttt{lk\_bills} & official & 810 & 1.68 & F \\
\texttt{vavuniyanet} & northern & 65,003 & 8.02 & P & \texttt{lk\_acts} & official & 581 & 1.53 & F \\
\texttt{jaffnazone} & northern & 55,023 & 6.45 & W & \texttt{np\_gov\_lk} & official & 2,360 & 0.46 & P \\
\texttt{newmannar} & northern & 41,866 & 6.42 & P & \texttt{jaffna\_dist\_secretariat} & official & 1,521 & 0.29 & F \\
\texttt{jaffnajournal} & northern & 33,345 & 4.54 & P & \texttt{pubad\_pdf} & official & 216 & 0.18 & F \\
\texttt{yarldeepam} & northern & 11,606 & 1.59 & P & \texttt{doa\_pdf} & official & 1 & 0.00 & F \\
\texttt{yarlvoice} & northern & 7,918 & 1.09 & P & \texttt{islamkalvi\_unmaiudayam} & religion & 539 & 0.45 & F \\
\texttt{yarl\_thinakkural} & northern & 6,408 & 0.76 & W & \texttt{jaffnarcdiocese} & religion & 4,281 & 0.30 & W \\
\texttt{nimirvu} & northern & 588 & 0.40 & W & \texttt{acju\_ta} & religion & 1,155 & 0.28 & W \\
\texttt{valampuri} & northern & 1,807 & 0.28 & W & \texttt{jdcsi} & religion & 21 & 0.00 & F \\
\texttt{jaffnavision} & northern & 2,181 & 0.18 & P & \texttt{saivaparipalanasabhai} & religion & 11 & 0.00 & P \\
\texttt{battinews} & eastern & 94,663 & 12.1 & P & \texttt{koneswaram\_com} & religion & 5 & 0.00 & F \\
\texttt{eluvannews} & eastern & 12,524 & 2.02 & P & \texttt{ravies\_pasupathy\_blog} & culture & 2,929 & 0.52 & W \\
\texttt{battimedia} & eastern & 12,125 & 1.44 & P & \texttt{puliyankoodal\_blog} & culture & 3,059 & 0.46 & W \\
\texttt{akattiyan} & eastern & 6,804 & 0.54 & F & \texttt{madathuvaasal} & culture & 509 & 0.37 & W \\
\texttt{supeedsam} & eastern & 2,971 & 0.46 & P & \texttt{hainalama} & culture & 678 & 0.32 & W \\
\texttt{kalmunainet} & eastern & 532 & 0.08 & W & \texttt{treasurehouseofjaffna} & culture & 1,123 & 0.25 & W \\
\texttt{karaitivu\_org} & eastern & 870 & 0.07 & F & \texttt{geevanathy} & culture & 533 & 0.17 & F \\
\texttt{kuruvi} & upcountry & 38,935 & 4.93 & W & \texttt{annogenonline} & culture & 69 & 0.06 & F \\
\texttt{karudannews} & upcountry & 13,118 & 1.62 & P & \texttt{karavaikkural\_blog} & culture & 103 & 0.05 & F \\
\texttt{malayagam} & upcountry & 9,859 & 1.19 & P & \texttt{shanmugam\_sivalingam} & culture & 47 & 0.04 & F \\
\texttt{kumurummalaikal\_blog} & upcountry & 722 & 0.19 & W & \texttt{battiinfo\_wp} & culture & 5 & 0.01 & P \\
\texttt{lindulajeeva\_blog} & upcountry & 100 & 0.08 & F & \texttt{seusl\_kalam} & education & 235 & 0.80 & F \\
\texttt{malayagam\_news\_blog} & upcountry & 330 & 0.04 & W & \texttt{esn\_ars} & education & 213 & 0.68 & W \\
\texttt{puthiyamalayagam\_blog} & upcountry & 103 & 0.04 & F & \texttt{seusl\_pravaham} & education & 67 & 0.22 & F \\
\texttt{jaffna\_muslim} & muslim & 120,726 & 18.7 & P & \texttt{cmb\_ktej} & education & 32 & 0.11 & F \\
\texttt{import\_mirror} & muslim & 77,352 & 13.7 & P & \texttt{esn\_neithal} & education & 16 & 0.04 & F \\
\texttt{puthithu} & muslim & 16,930 & 2.60 & P & \texttt{jfn\_arts\_pdf} & education & 4 & 0.03 & P \\
\texttt{makkalviruppam\_blog} & muslim & 15,727 & 2.50 & P & \texttt{ta\_wikibooks\_lk} & education & 4 & 0.00 & P \\
\texttt{madawala\_news} & muslim & 10,825 & 1.55 & P & \texttt{jaffna\_hindu\_college} & education & 3 & 0.00 & P \\
\texttt{sammanthuraiweb\_blog} & muslim & 1,482 & 0.19 & P & \texttt{ta\_wikipedia\_lk} & reference & 7,518 & 1.43 & W \\
\texttt{yourkattankudy} & muslim & 599 & 0.10 & W & \texttt{ta\_wikinews\_lk} & reference & 236 & 0.04 & P \\
\texttt{lk\_muslimaffairs} & muslim & 9 & 0.00 & F & \texttt{ta\_wiktionary\_lk} & reference & 133 & 0.00 & F \\
\texttt{ibc\_tamil} & diaspora & 116,678 & 14.9 & P & \texttt{ta\_wikiquote\_lk} & reference & 4 & 0.00 & F \\
\texttt{jvp\_news} & diaspora & 93,422 & 9.64 & P & \texttt{noolthettam} & heritage & 10,594 & 1.35 & P \\
\texttt{global\_tamil\_news} & diaspora & 52,405 & 7.40 & W & \texttt{internet\_archive\_lk} & heritage & 37 & 1.02 & F \\
\texttt{pathivukal} & diaspora & 8,301 & 7.36 & F & \texttt{heritage\_figures\_lk} & heritage & 39 & 0.96 & F \\
\texttt{athavan} & diaspora & 66,834 & 7.20 & P & \texttt{project\_madurai\_lk} & heritage & 31 & 0.49 & F \\
\texttt{pathivu} & diaspora & 38,543 & 5.04 & P & \texttt{ta\_wikisource\_lk} & heritage & 4 & 0.03 & P \\
\texttt{inioru} & diaspora & 11,302 & 3.68 & W & \texttt{fte\_lk} & literature & 26 & 0.48 & F \\
\texttt{thesamnet} & diaspora & 16,864 & 3.03 & P & & & & & \\
\bottomrule
\end{tabular}
\caption{Released documents and words per source, by the source identifiers of the release metadata. QA = outcome of the automatic per-source checks (P pass, W warn, F fail, see Appendix~\ref{app:qa}).}
\label{tab:sources}
\end{table*}

\paragraph{Datasheet summary.}
\label{app:datasheet}
The full datasheet \citep{gebru2021datasheets} and data statement
\citep{bender-friedman-2018-data} accompany the corpus.
\textbf{Variety:} Tamil as written in Sri Lanka and by Sri Lankan communities
abroad (BCP-47 \texttt{ta-LK}): Sri Lankan Tamil, Malaiyaha Tamil and Sri
Lankan Muslim Tamil, labelled per outlet.
\textbf{Speakers:} in the 2024 census, Sri Lanka Tamils number 2,681,627
(12.31\%), Indian Tamils/Malaiyaha Thamilar 600,360 (2.76\%) and Sri Lanka
Moors 2,283,246 (10.47\%) of 21,781,800 people \citep{dcs2024census}.
Ethnicity is not mother tongue. Tamil is an official and national language
\citep{srilankaconstitution2023}.
\textbf{Representativeness:} news and official text dominate, the Eastern and
Upcountry strata are thin, and Wikimedia pages are a topic sample.
\textbf{Annotators:} none recruited; the authors checked the lists.

\paragraph{Indian comparison sample.} Indian outlets are crawled under the
same policy with date-spread sampling (a fixed number of days per month and
URLs per day) and extracted with the \sltc\ pipeline. Varta articles are
capped per outlet and year and spread over months. Outlets that signal
AI-training opt-outs, and non-Indian outlets in Varta, are excluded. Outlets
with a common owner form one group. Malai Murasu is merged with the Thanthi
group as a conservative choice. Outlet groups are tiered on both sides. Indian tiers are
national dailies, regional broadcasters and small portals. Sri Lankan tiers are
Tamil-first local outlets, Colombo broadcasters and diaspora outlets. In the
matched sample, an inflection-aware name list masks each entity as one
\texttt{[ENT]} token that keeps its case suffix.

\section{Provenance Audit and Quality Control}
\label{app:audit}

This appendix gives the protocol of the provenance audit of multilingual web corpora
(\S\ref{sec:audit}) and the quality control of \sltc.

\subsection{Provenance of Tamil text in multilingual web corpora}

\paragraph{Data.} We use the complete Tamil subsets of FineWeb2 (train and
test splits), HPLT~v2 cleaned and GlotCC~v1, each at a fixed repository
revision. Each document is reduced to its URL, host, whitespace word count,
character count, crawl year and four marker flags: Sri Lankan place names
other than the country name, the name Sri Lanka, Tamil Nadu places, and
Singapore or Malaysia. CulturaX is gated and MADLAD-400 has no URLs, so neither
is audited.

\paragraph{Labelling rules.} Rules apply in order to sites. A site is a
registrable domain under the public-suffix list, and each blog and
multi-tenant subdomain counts as a separate site. (a)~A \texttt{.lk} domain is Sri Lankan.
(b)~A site in the \sltc\ registry takes its registry country, with outlets run
from abroad counted as diaspora. Multi-origin platforms (Wikipedia, Internet
Archive) are ignored, and registry entries whose origin was itself derived from
the audit labels are not used. (c)~A list of the largest sites, compiled in
descending order of documents until 95\% of documents or 1,000 sites per
corpus are covered. Each label has a basis (outlet knowledge, host name,
content markers, URL path or homepage) and a confidence. (d)~\texttt{.in}, \texttt{.sg} and
\texttt{.my} domains in the tail. Other sites stay unlabelled. Homepages were
fetched only where robots and opt-out signals allowed.

\paragraph{Validity of the labels.} The place-name
marker rule was calibrated on 732 sites whose labels do not use markers:
Sri Lankan precision 99.7\% (327/328) at 72\% recall, and Indian precision
96.8\% (209/216) at 77\% recall. The rule identifies sites \emph{focused} on
Sri Lanka. It does not show where a site is run or which variety it uses.

\paragraph{Author check of the site labels.} After the analysis, the authors
checked the labels of 339 sites: the 90 largest sites and 249 other sites
with at least 1,000 documents and a model-assisted Sri Lankan label. Of the
260 sites labelled Sri Lankan or diaspora, they confirmed 99 and moved 4 to
Indian (at most 0.2\% of Tamil words). They could not confirm where the other
157 are run, mostly because the site is offline or gives no address. Of the
67 sites labelled Indian, they confirmed 58, moved 1 to diaspora and could not
confirm 8. Table~\ref{tab:audit} uses the labels as they were before this
check. Its row \emph{unconfirmed left out} drops the 157 unconfirmed and
4 moved sites, which gives 8.0\%, 5.6\% and 7.2\%. Smaller model-labelled
sites were not checked, so the strict floor remains the conservative bound.

\paragraph{Estimates.} Shares are computed over documents as released (no
cross-site deduplication), in documents and in whitespace words. We report
three bounds: \emph{strict}, the strict floor of Table~\ref{tab:audit} (rules
a and b and known outlets only); \emph{headline} (all labels); and
\emph{upper} (unknown and tail sites counted as Sri Lankan). Intervals
come from a Poisson(1) cluster bootstrap over sites with 2,000 replicates. The
unlabelled tail is estimated from a random sample of about 200 documents per
corpus (Wilson intervals for documents, a ratio estimator for words). The
corpora hold 775,207, 752,616 and 61,703 distinct Sri Lankan URLs. The Jaccard
overlap of the FineWeb2 and HPLT Sri Lankan URLs is 0.14 (all URLs: 0.155),
and 85\% of the union of 1.38M Sri Lankan URLs occur in one corpus only.

\subsection{Quality control of SLTC}
\label{app:qa}

\paragraph{Reading.} Following \citet{kreutzer2022quality}, reviewers read
seeded samples of 20--30 documents per source (1,091 documents in all) in full,
using only the documents and a rubric. The reading was model-assisted. It
identified the defect classes that the rules of Appendix~\ref{app:corpus}
address: translations and world or Indian news items that would otherwise
carry a variety label, registers of private persons, glyph-decoding garbage in
official PDFs, lost lead paragraphs, template dates and page templates,
Hansard procedural fragments, and syndicated copies. For each filter rule, 50
drops and 50 keeps near its threshold were judged. In these samples, 30 of 30
excluded land documents were owner schedules, and 79 of 79 BBC matches were
BBC-derived. Of the excluded horoscopes, 20 of 20 were horoscopes, while 18 of
20 nearby keeps were news about astrologers. Of the excluded Hansard
fragments, 41 of 42 were procedural, and 17 of 20 documents retained by the body-based low-Tamil
rule were Tamil articles. Where a document's status was unclear (translation,
Indian copy, mixed authorship), the variety label was withheld, and registers
of private persons were excluded rather than masked.

\paragraph{Automatic checks.} Each source is scored on a seeded sample of
2,000 documents, with duplicates counted over the whole source. The checks
cover short documents, low Tamil share, low lexicon hit rate, invalid Tamil
sequences, mojibake, recurring first or last lines, widget markers, an
anaphoric first line (a proxy for a lost lead), repeated paragraphs, exact and
near duplicates, missing, future and modal dates, empty or modal titles, and
residual personal data after masking. \emph{Warn} thresholds sit just above
the worst clean, well-extracted news source. \emph{Fail} thresholds sit where
reading found a visible, systematic defect. Of the 119 released sources, 47
pass, 39 warn and 33 fail at least one check (Table~\ref{tab:sources}). A
failing source is released only if at least 20 of its documents were read and
the failing check was shown to be caused by its content (\eg martyr notices or
literary register). Four government web sources did not meet this rule and
are excluded (their PDFs are kept).

\paragraph{Limits.} The checks measure symptoms. Lost leads that do not open
anaphorically, Indian copy, mixed authorship and article-boundary errors in
academic PDFs were found only by reading, which the checks cannot replace, and
the reading covered samples, not every document.

\section{Divergence Measures: Details}
\label{app:divergence}

This appendix gives the sampling designs, measures, models and sensitivity
analyses behind \S\ref{sec:divergence}. Two designs compare outlet groups
(news outlets merged by owner). The primary \emph{pairwise comparison}
compares every pair of groups on equal, period-matched samples. The
\emph{pooled comparison} compares two halves of each country's groups on
larger samples. In both, the cross-country divergence is divided by the
divergence within a country computed the same way.

\paragraph{Tokens.}
Tokens are runs of Tamil and Latin letters from entity-masked, repaired text.
Digits and entity tokens are dropped in masked configurations.

\paragraph{Pooled comparison.}
Each replicate splits each country's outlet groups into two disjoint halves
with exactly the same number of groups, because pooling more outlets lowers
divergence. Word budgets per period (2019--2021, 2022--2024, 2025--2026) are set by
water-filling, capped by what the poorer half holds. Four samples of exactly
$N$ words are then drawn, each spread evenly over its outlets. The cross-country value is the mean
of the four Sri Lankan-half $\times$ Indian-half values. Ratios and differences
are paired per replicate, and intervals are percentiles over replicates. These
intervals do not resample outlets, so they understate outlet uncertainty.
This is why the pairwise comparison is primary. We use $N=200{,}000$ words per sample, 19
groups per half and 40 replicates.

\paragraph{Pairwise comparison.}
The pairwise comparison uses 107,083 pool documents (8.56M Sri Lankan and
6.77M Indian words). It covers all outlet-group pairs (and the Dinamani
edition pairs) at a fixed $N$, with periods matched per pair and 10 replicates per pair. Intervals
come from an outlet-group bootstrap, where a pair's weight is the product of
its outlets' multiplicities. The test permutes country labels over outlet
groups (1,000 permutations). We use $N=20{,}000$ words per side, which gives
1,289 cross-country, 630 Indian, 689 Sri Lankan and 3 edition pairs (473
pairs had too little period-matched text). Against the Indian--Indian
baseline, the cross-country ratio is 1.28 [1.24, 1.33] for word JSD, 1.60
[1.44, 1.77] for character 3-grams, 1.32 for character 5-grams and 1.30
[1.26, 1.34] for OOV. Against pairs of Dinamani editions the word-JSD ratio is
1.51 [1.48, 1.55]. The ratio grows with $N$, because
JSD falls with sample size and the within-country floor falls faster: in an
exploratory check that was not pre-registered, $N=3{,}549$ gives a word-JSD
ratio of 1.12 [1.10, 1.14], against 1.28 at $N=20{,}000$.

\paragraph{Measures.}
We compute Jensen--Shannon divergence (JSD, base 2) of word, character
3-gram and 5-gram distributions. We also compute the out-of-vocabulary (OOV)
rate in both directions, one minus the Jaccard similarity of the word types,
and a keyword count. A keyword has $G^2\geq15.13$ (i.e.\ $p<10^{-4}$) and an
absolute $\log_2$ frequency ratio of at least 1. Concept-preference divergence
is the token-weighted mean, over concepts with $\geq3$ tokens on each side, of
the absolute difference between the two samples' SL-form rates (the share of
a concept's occurrences in the Sri Lankan form). Keyness uses the
largest equal, period-matched sample and reports dispersion (number of outlets,
share of the top outlet). A keyword is \emph{dispersed} if it occurs in at least
three outlets and no outlet contributes more than half.

\paragraph{Mixed models.}
We fit binomial logistic regressions of the Sri Lankan form against the
Indian form, with a random intercept per outlet group. There is one model per
concept (intercept and Sri Lankan indicator), a pooled model (plus concept
indicators), and a model by Sri Lankan tier (Indian outlets as reference).
In the pooled model, the Sri Lankan coefficient is 6.86 log-odds (SE 0.21). Models are fitted by adaptive Gauss--Hermite quadrature
(20 nodes) with weak priors ($\mathcal{N}(0,10^2)$ on coefficients, half-normal(2.5)
on the outlet SD).

\paragraph{Sensitivity.} The pooled comparison gives a word-JSD ratio of
1.94 [1.88, 2.00] in the main setting, with 40 of 40 replicates above 1. The
ratio is 2.03 without masking and 1.94 without diaspora outlets, so dropping
diaspora outlets does not shrink the gap. The pre-registered concept \emph{Toronto}
(\ta{ரொறன்ரோ}/\ta{டொராண்டோ}) occurs only 11 times in the divergence data, too
rarely to measure in news.

\begin{figure*}[t]
\centering
\includegraphics[width=\textwidth]{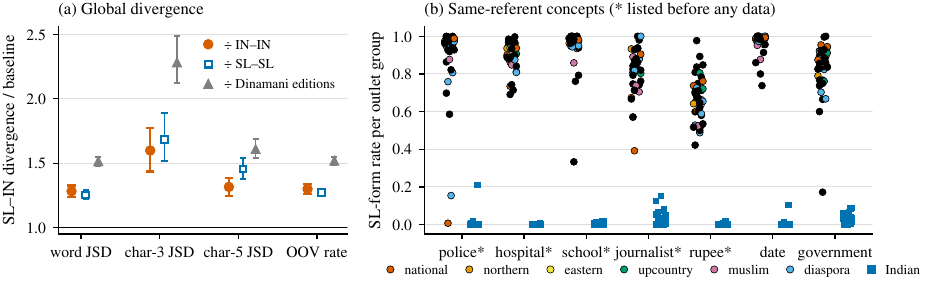}
\caption{Divergence by measure and concept preferences by outlet (pairwise
comparison, 41 Sri Lankan and 38 Indian
groups). (a)~Sri
Lankan--Indian divergence divided by Indian--Indian divergence (circles), by Sri
Lankan--Sri Lankan divergence (squares) and by the Dinamani edition-vs-edition
floor (triangles), per measure, with 95\% outlet-bootstrap intervals. A ratio of 1 means
no excess. All ratios lie above 1. Against Indian--Indian divergence they
range from 1.28 (word JSD) to 1.60 (character 3-grams).
(b)~Rate of the Sri Lankan form for each same-referent concept, one dot per
outlet group with at least 3 tokens. Sri Lankan groups are coloured by stratum,
and Indian groups are squares ($^*$: listed before any data were inspected).}
\label{fig:divergence-detail}
\end{figure*}

\begin{figure*}[p]
\centering
\includegraphics[width=\textwidth]{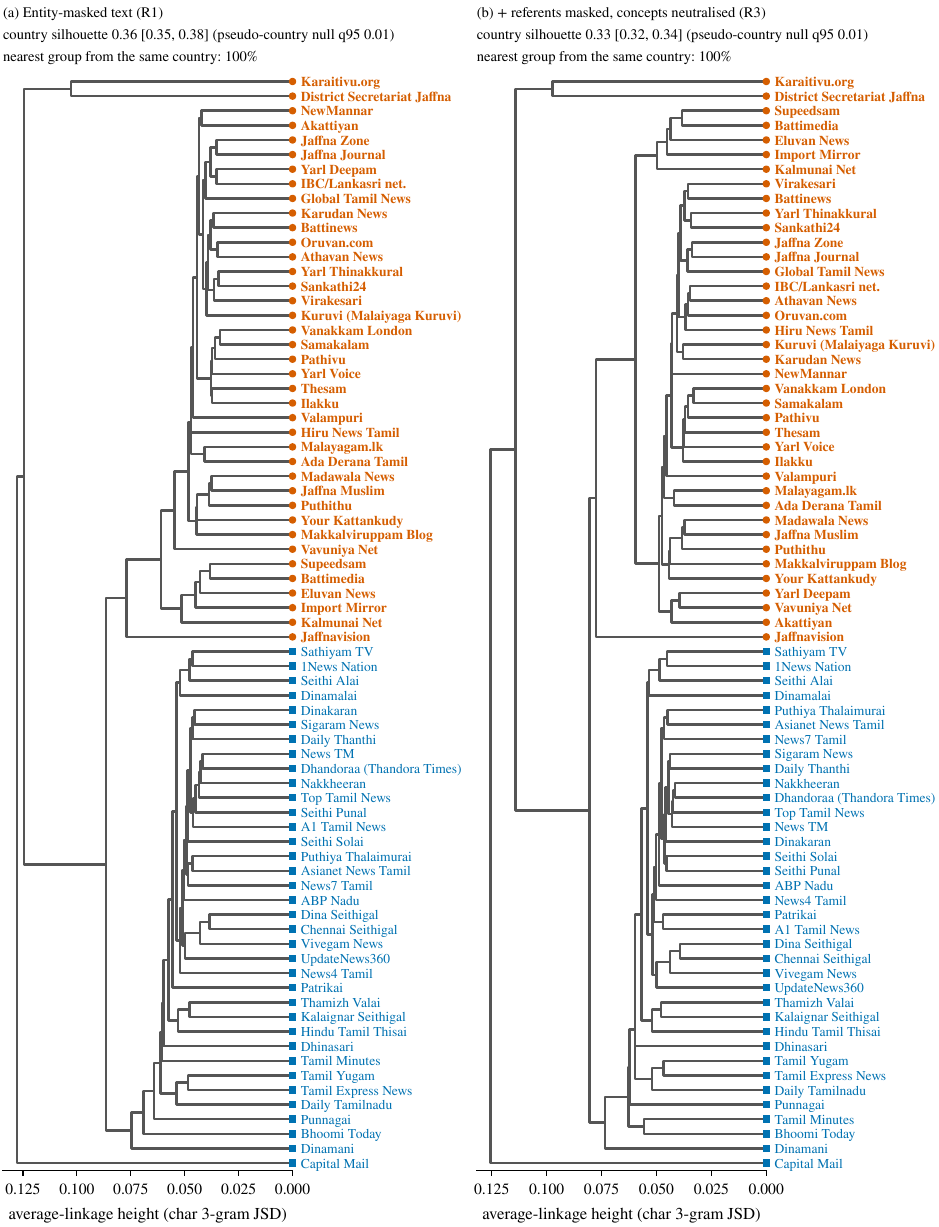}
\caption{Outlet groups cluster by country, and still do after referents are
masked and concept pairs neutralised. Average-linkage dendrograms of character
3-gram JSD between outlet groups (15,000 tokens per group, mean of 10 samples) on
(a)~entity-masked text (ladder rung R1, \S\ref{sec:controls}) and (b)~text with
referent terms masked and both forms of each concept pair mapped to one token
(R3). Sri Lankan groups have bold labels and circles, Indian groups squares. Each title gives the
country silhouette with a 95\% interval over 80\% outlet subsamples, the 95th
percentile of a pseudo-country null (random halves of one country's groups) and
the share of groups whose nearest group is from the same country. Groups that join
last are single-topic or atypical outlets. They do not form a third variety.}
\label{fig:dendrogram}
\end{figure*}

\section{Conventions Beyond the Concept List}
\label{app:profile}

This appendix describes the exploratory feature profile behind the four
families of conventions in \S\ref{sec:divergence}.

\begin{figure*}[t]
\centering
\includegraphics[width=\textwidth]{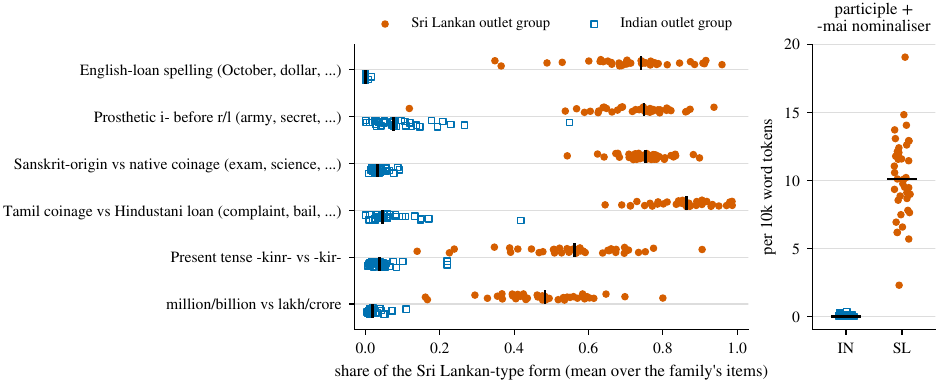}
\caption{Conventions beyond the concept list. Each dot is one news outlet group,
and bars are country medians. The two countries' dots barely overlap, except in
the prosthetic row. Left: share of the Sri Lankan-type form, averaged over each
family's same-referent items: English-loan spelling
(\ta{ஒக்டோபர்}/\ta{அக்டோபர்}, \ta{டொலர்}/\ta{டாலர்}), prosthetic \ta{இ} before
\ta{ர}/\ta{ல} (\ta{இராணுவம்}/\ta{ராணுவம்}), Sanskrit-origin vs native-Tamil
coinage (\ta{பரீட்சை}/\ta{தேர்வு}), Tamil coinage vs Hindustani loan
(\ta{முறைப்பாடு}/\ta{புகார்}), present tense \ta{-கின்ற-} vs \ta{-கிற-}, and
million/billion vs lakh/crore (a numbering convention outside
Table~\ref{tab:profile}). Right: participle + \ta{-மை} nominalisations
(\ta{கைதுசெய்யப்பட்டமை} `having been arrested') per 10k words.
38--40 Sri Lankan and 36 Indian groups per row.}
\label{fig:profile}
\end{figure*}

\begin{table*}[t]
\centering\footnotesize
\setlength{\tabcolsep}{4pt}
\begin{tabular}{@{}l>{\raggedright\arraybackslash}p{3.25cm}>{\raggedright\arraybackslash}p{3.25cm}ccc@{}}
\toprule
Family & Sri Lankan forms & Indian forms & SL / IN & Overlap & SL non-news \\
\midrule
Loan spelling & \ta{ஒக்டோபர்}, \ta{டொலர்}, \ta{பெப்ரவரி}, \ta{மீற்றர்} & \ta{அக்டோபர்}, \ta{டாலர்}, \ta{பிப்ரவரி}, \ta{மீட்டர்} & 0.74 / 0.00 & no & 0.37--0.86 \\
Prosthetic \ta{இ} (\ta{ர}/\ta{ல}) & \ta{இராணுவம்}, \ta{இரகசியம்}, \ta{இலஞ்சம்} & \ta{ராணுவம்}, \ta{ரகசியம்}, \ta{லஞ்சம்} & 0.75 / 0.07 & 2 SL/10 IN & 0.56--0.92 \\
Stratum: Sanskrit/native & \ta{பரீட்சை}, \ta{விஞ்ஞான}, \ta{அபிவிருத்தி} & \ta{தேர்வு}, \ta{அறிவியல்}, \ta{வளர்ச்சி} & 0.75 / 0.03 & no & 0.49--0.80 \\
Stratum: Tamil/Hindustani & \ta{முறைப்பாடு}, \ta{பிணை}, \ta{சட்டமூலம்} & \ta{புகார்}, \ta{ஜாமீன்}, \ta{மசோதா} & 0.86 / 0.05 & no & 0.62--1.00 \\
Morphology: present & \ta{-கின்றது} & \ta{-கிறது} & 0.56 / 0.04 & slight & 0.38--0.86 \\
Morphology: nominaliser & \ta{-ப்பட்டமை}, \ta{-ந்தமை} & \ta{-அது}, \ta{என்பது} & 10.1 / 0.0 & no & 2.1--7.8 \\
\bottomrule
\end{tabular}
\caption{Four families of conventions that separate Sri Lankan and Indian news
outlets. Glosses: October, dollar, February, metre; army, secret, bribe;
exam, science, development; complaint, bail, bill. \emph{SL / IN}: median over
outlet groups of the share of the Sri Lankan-type form (mean of per-item shares),
or per 10k words for the nominaliser. \emph{Overlap}: whether any outlet group
lies inside the other country's range. In the prosthetic row, two Sri Lankan
groups fall in the Indian range, and one of them (0.12) widens the Sri Lankan
range so that it covers ten Indian groups. \emph{SL non-news}: range over Sri
Lankan parliamentary, official, religious, literary and academic text
(variety-labelled documents, with official text from one source).
}
\label{tab:profile}
\end{table*}

\paragraph{Design.}
This secondary analysis is exploratory. As in \S\ref{sec:divergence}, the unit is the outlet group
(news outlets merged by owner). We measure 113 pre-declared features (104 testable) of
orthography, numbers, lexical choice and morphology.
The features were fixed before computation and are measured on entity-masked
news (number and punctuation features on unmasked text). A country's value
is the unweighted mean of its outlets. A feature is \emph{robust} if it meets
five conditions. (i)~A permutation test of country labels over outlet groups
(2,000 permutations) gives $q<0.05$, where $q$ is the $p$-value after
Benjamini--Hochberg correction over the testable features
\citep{benjamini1995fdr}. (ii)~The outlet-bootstrap 95\% interval excludes 0.
(iii)~The difference exceeds the within-country split-half baseline (95th
percentile over 1,000 random splits). (iv)~At least 80\% of each country's
outlets lie on their own side of the midpoint between the two country
medians. (v)~The sign holds on unmasked text and in 2020--2022. Family values average per-item shares, so that word
frequency does not mix with form choice. The prosthetic family uses a
label-agnostic list of (\ta{இ}$X$, $X$) pairs. Removing word fragments from
this list was a post hoc step. The same features are computed on
Sri Lankan parliamentary, official, religious, literary and academic text.
Indian non-news text is thin (Dinamani's religion pages and Kalki, 167
documents, with general Tamil Wikipedia as a mixed reference), so claims
outside news are Sri Lankan-side claims.

\paragraph{Results.}
61 features pass the rule. We report only the conventions of
Table~\ref{tab:profile} and Figure~\ref{fig:profile}, none of whose items is in
Table~\ref{tab:concepts}. Other robust features are excluded, for the
following reasons. Passive and genitive rates and word length track register (Sri
Lankan news is more formal, and Sri Lankan essays fall on the Indian side for
passives and word length). Paragraph length and punctuation differ between
Varta and our own Indian crawls, so they are collection artefacts. Connectives belong to the register cue list of
\S\ref{sec:controls}, and the position of the currency sign overlaps the
\emph{rupee} concept. Several expected differences do not hold. The spelling
of English alveolar \emph{t} as \ta{ற} is tied to particular words and is not a general rule: Sri
Lankan outlets keep it in some loans such as \ta{மீற்றர்} `metre' but write
\ta{கிரிக்கெட்} `cricket' as Indian outlets do. The overall rate of Grantha
letters does not differ, \ta{டொக்டர்} `doctor' splits Sri Lankan outlets, and
the third-person plural \ta{-கின்றனர்} is shared. Each family keeps its sign in
the 2020--2022 window, with only our own Indian crawls, and, where testable, in
the COVID and international topic subsets.

\paragraph{Reading.}
We do not claim these conventions as new observations. The vocabulary families
show that neither variety is simply the more purist one. Sri Lankan formal
writing keeps Sanskrit-origin words that Tamil Nadu's purist movement replaced
with native coinages \citep{kailasapathy1979purist,ramaswamy1997passions},
while Indian news keeps administrative loans from Hindustani (\ta{புகார்},
\ta{ஜாமீன்}) where Sri Lankan news in our data uses Tamil coinages
(Table~\ref{tab:profile}). This
appendix adds their measurement per outlet, against within-country baselines
and outside news.

\section{Classifier and Controls: Details}
\label{app:controls}

This appendix gives the classifier settings, nulls, lists and checks behind
\S\ref{sec:controls}. The classifier tells Sri Lankan from Indian passages and
is always tested on outlet groups (news outlets merged by owner) that it did
not see in training. Scores are macro-F1, the unweighted mean of the F1
scores of the two countries. A \emph{null} is the score expected when country
carries no signal. The control ladder removes successively more signal: R0
raw text, R1 entities masked, R2 also referent and institution terms masked,
R3 also both forms of each concept pair mapped to one token, and R4 only the
most frequent words kept.

\paragraph{Passages and folds.}
Passages have 40--120 words, a Tamil share $\geq0.85$ and a mask ratio
$\leq0.25$, with at most three per document. We use five outlet-group folds and
three repeats. Features are TF-IDF character 1--5-grams and word 1--2-grams
with a minimum document frequency of 2 and at most 300k features. The logistic
regression uses a fixed $C{=}5$. Intervals come from 1,000 bootstrap draws over
documents and over outlet groups. There are 5,035 passages in all (2,305 Sri
Lankan, 2,730 Indian).

\paragraph{Nulls and random splits.}
Country labels are permuted over outlet groups (1,000 permutations for headline
tests). Pseudo-countries split one country's groups into random halves (20
splits per country), and the classifier is trained to separate the halves.
Random splits put passages of one outlet in both training and test data. On
such splits, within-country classifiers reach 0.93--0.96 for Indian outlet
pairs, 0.73--0.93 for Sri Lankan pairs (10 pairs each) and 0.88--0.90 for
Dinamani editions. Sri Lankan vs.\ Indian on a random split gives 0.98.
Random-split scores are therefore not evidence of variety.

\paragraph{Ladder lists.}
Referent and institution terms (34 patterns over offices, administrative units,
legislatures, courts and local government) are matched on consecutive tokens
and replaced as one span. Concept neutralisation maps both forms of each pair in
Table~\ref{tab:concepts} to one token per concept and keeps suffixes. R4 ranks
words by class-averaged relative frequency in the training fold.

\paragraph{Variety-blind topic labeller.}
The labeller is trained only on Indian documents outside the matched set, with
labels mapped from Indian URL sections, and is applied to R3 text. It is valid
only if its accuracy on each held-out Indian outlet with at least 200 labelled
documents is $\geq0.8$. The comparison with non-negative matrix factorisation (NMF) uses 12 topics
fitted on the matched passages, with and without concept neutralisation. The
labeller fails its rule: ABP Nadu (223 documents) reaches only 0.722, while
the other seven such outlets reach 0.92--0.98. Because the topic rule removes Indian world items,
the labeller has three topic classes. Its probabilities alone predict country
at 0.55.

\paragraph{Event matching.}
A candidate pair of a Sri Lankan and an Indian article must fall within
$\pm2$ days and share at least 2 salient keys in entity-masked text. Keys are 5-character spelling-skeleton prefixes of
words that occur in at most 1\% of documents, or numbers of two or more digits
that are not years. Similarity is the cosine of multilingual E5-base
embeddings of the title plus the first 200 words, with mean pooling, at a
threshold of 0.915 set on a development sample (0.90 as a sensitivity
setting). The pool gives 37,712 cross-country candidates and 219 Sri
Lankan--Indian pairs at 0.915 (551 at 0.90). Ten of the 219 are international
stories. The pre-registered rule requires 100 pairs confirmed by native
speakers. No pair was confirmed, so the precision of the pairs is unknown and
the check is underpowered. With both
outlets held out, the classifier picks the Sri Lankan side in 0.973 of the 219
pairs at R1 and 0.954 at R3, but NMF topics alone reach 0.932: articles on one
event still differ in topic. These values are descriptive.

\paragraph{Within Sri Lanka.}
Sri Lankan outlet groups are sorted into three \emph{tiers}: Tamil-first
local outlets, Colombo broadcasters and diaspora outlets. The tiers and 13
candidate \emph{translation formulae}, set phrases that may mark translated
copy (\ta{தொடர்பில்}, \ta{இதேவேளை}, \ldots), were drafted from registry
evidence. The tier list covers 17 of the 41 Sri Lankan groups (9 local, 2 broadcaster, 6 diaspora). The other 24 are left
out of the tier analysis. The rule supports broadcaster
translationese, a broadcaster style shaped by translation, only if Colombo
broadcasters exceed local outlets on both the SL-form rate and the formula
rate. Formula rates are 16.1 [13.9, 18.4],
23.1 [18.0, 28.1] and 18.0 [16.2, 20.0] per 1k tokens for Tamil-first local
outlets, broadcasters and diaspora outlets (Indian 1.2). The intervals overlap,
broadcasters have the lower SL-form rate (0.70 against 0.82), and the
broadcaster tier has 2 groups, fewer than the 3 a test needs. The rule is
therefore not supported, and tier results are descriptive.

\paragraph{Source format and shared topics.}
For 2020 to mid-2022 the Indian side is mostly Varta text, whose paragraph
length and punctuation may differ from our crawls. We therefore repeated R1
and R3 without Varta (12 Indian outlet groups, years matched on both sides)
and with every punctuation mark and whitespace run replaced by one space. R1
falls from 0.980 to 0.972 [0.958, 0.978] and R3 from 0.973 to 0.963 [0.948,
0.970]. Normalising alone changes each score by 0.001. We also trained and
tested inside two shared-topic subsets. Within COVID news (128 Sri Lankan and
166 Indian passages) R1 is 0.979 [0.963, 0.992] and R3 0.961 [0.936, 0.981].
The international subset holds only 92 passages, and its scores (0.72 with
character features, 0.86--0.88 with word features) cannot separate a topic
effect from the small training set. The rule that assigns documents to these
subsets is not fully symmetric: Sri Lankan documents need more Sri Lankan than
foreign cues, while Indian documents with tied or no cues are kept.

\paragraph{Statistics.}
Holm correction, which adjusts $p$-values for the number of tests in a
family, covers the main permutation tests of the classifier, the ladder
tests (R3 and R4-100, both feature types) and the pairwise divergence tests
(word, character 3- and 5-gram JSD, OOV, concept divergence). With 1,000
permutations the smallest raw $p$ is 0.001, so the smallest Holm $p$ over the
15 tests is 0.015. All 15 tests reach it.

\paragraph{Author check of the lists.}
After the confirmatory analysis, the authors checked every list. All 38 forms
of the 14 concept pairs were judged correct for their side. Of the 34 referent
patterns, 29 were confirmed as institution or office terms of their side, 4
were not and 1 was unclear. Of the 304 entries of the masking name list, 294
are names, 9 are not names on their own and 1 was unclear. Of the 113
convention features, 78 pair a Sri Lankan form with an Indian form. The
authors judged 66 of these pairs equivalent and 11 not equivalent, mostly
because the two words overlap in meaning without being interchangeable. One
pair was not judged. Four of the 11
belong to the two vocabulary families of Table~\ref{tab:profile}, so those
family values mix a few near-synonyms with true pairs. Of the 21 outlets in
the tier list, the authors agreed with the tier of 15, were unsure of 5 and
placed 1 in another tier. Of the 13 translation formulae, 5 read to them as
translated or press-release Tamil, 6 did not and 2 were unclear, so the
formula rate is a weak marker of translation. No list was changed after the
check. Every reported number uses the lists as they were fixed in advance.

\paragraph{Pre-registration.}
The decision rules, thresholds, test family, lists, masking gazetteer and
sampling configurations were fixed in a dated internal protocol, with hashes
of the lists and configurations, before the confirmatory analysis was run.
The protocol was not deposited in a public registry. No setting that affects
a reported number was changed afterwards. The confirmatory analysis departs
from the original plan in six ways. The sixth concerns the lists: the plan
required native speakers to check them before the run, but the authors
checked them only afterwards and left them unchanged. The other five were
decided before the run. The topic rule is applied to both countries: Sri Lankan
documents must carry the corpus's variety label, and Indian world, Sri Lanka
and cinema items are removed. A recurring comment-policy footer of Dinamani is
removed. Indian outlet groups are formed by owner and include Varta outlets.
Sample sizes are capped (300 pool documents per source and year, 200 matched
documents per country and year, 20,000 words per pairwise sample). Fine-tuned
encoders were not evaluated, so all classifier results are linear.

\begin{figure*}[t]
\centering
\includegraphics[width=\textwidth]{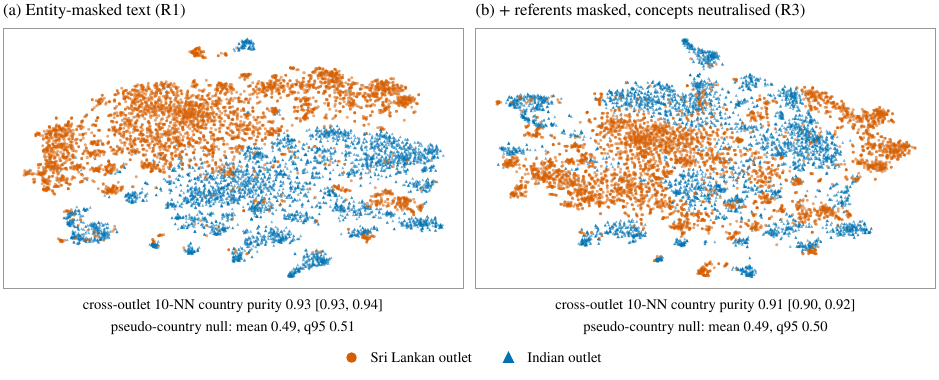}
\caption{Documents separate by country without the concept words. Each panel
is a t-SNE projection of documents (character 2--4-gram TF-IDF of the first 400
words, reduced to 100 SVD dimensions), with up to 120 documents per outlet group
and equal numbers per country, on (a)~entity-masked text (R1) and (b)~R3 text.
Insets give cross-outlet $k$-NN country purity: the share of a document's 10
nearest neighbours (cosine, SVD space) that come from its own country when
every document of its own outlet group is excluded, so house style cannot help.
Intervals are 95\% outlet-group bootstrap intervals. The null uses random halves
of one country's groups. Positions are for display only. Purity is computed in
the 100-dimensional space.}
\label{fig:docmap}
\end{figure*}

\section{Further Analyses and Figures}
\label{app:insights}

This appendix shows how SLTC is built and what its labels make measurable.
The unit of analysis is the outlet, and every interval is a 95\% bootstrap
interval over outlets. \emph{Strata} are the subsets of the corpus reported
separately: news by region (Northern, Eastern, Upcountry), community (Muslim),
national and diaspora outlets, and the non-news strata of
Table~\ref{tab:corpus}. A $q$ value is a $p$-value after correction for
multiple tests.

\begin{figure*}[t]
\centering
\includegraphics[width=\textwidth]{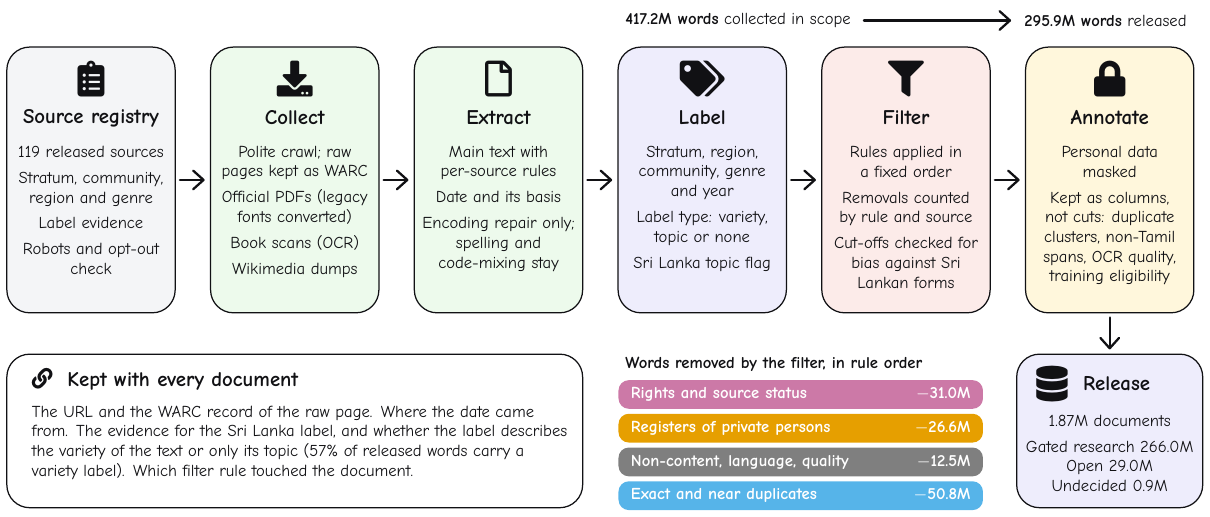}
\caption{How SLTC is built. Text moves from left to right through six steps
and ends in the release. The coloured bars give the words that the filter
removes, grouped as in Figure~\ref{fig:e9-waterfall}.}
\label{fig:e9-pipeline}
\end{figure*}

\begin{figure*}[t]
\centering
\includegraphics[width=\textwidth]{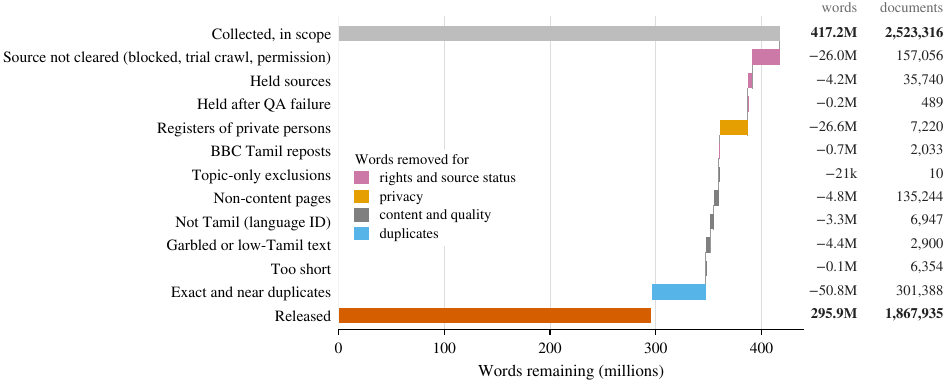}
\caption{Words that remain after each release rule. The rules are applied
from top to bottom, and each document is counted at the first rule that
removes it. Of \eix{wf.inscope_words_m}M collected words,
\eix{wf.released_words_m}M (\eix{wf.kept_pct}\%) are released.}
\label{fig:e9-waterfall}
\end{figure*}

\paragraph{Construction (Figures~\ref{fig:e9-pipeline} and~\ref{fig:e9-waterfall}).}
The two largest cuts are not about text quality: registers of private persons
account for \eix{wf.privacy_register_pct}\% of the collected words and
duplicates for \eix{wf.duplicate_pct}\%, while garbled and non-Tamil text
together account for less than 3\%.

\begin{figure*}[t]
\centering
\includegraphics[width=\textwidth]{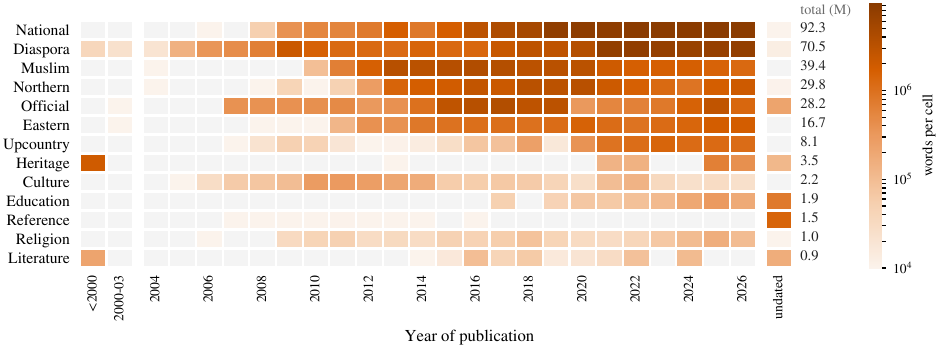}
\caption{Words per stratum and year of publication. Darker cells hold more
words (log scale), and grey cells are empty. The column on the right gives the
total per stratum in millions of words.}
\label{fig:e9-coverage}
\end{figure*}

\paragraph{Coverage over time (Figure~\ref{fig:e9-coverage}).}
SLTC is mostly recent text: \eix{cov.pct_words_2020plus}\% of the words were
published in 2020 or later and \eix{cov.pct_words_pre2010}\% before 2010.
Coverage is uneven across strata. The Upcountry stratum has little text
before 2020 (\eix{cov.upcountry_pct_2020plus}\% of its words are from 2020 or
later), so comparisons over time should be made within one outlet.

\begin{figure*}[t]
\centering
\includegraphics[width=\textwidth]{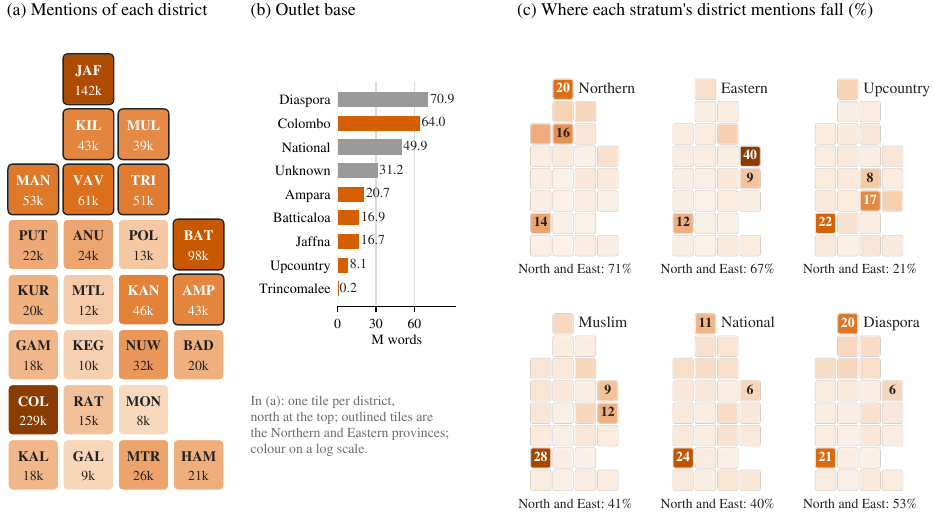}
\caption{What the text is about and where it comes from. (a)~SLTC documents
that name each of the 25 districts. (b)~Words by the outlet's base. (c)~For
six strata, the share of district mentions per district (three largest
printed). Tiles are a schematic grid. Kandy (KAN) and Galle (GAL) are lower
bounds, because both names are also common Tamil words.}
\label{fig:e9-tilemap}
\end{figure*}

\paragraph{Geography (Figure~\ref{fig:e9-tilemap}).}
A district is named in \eix{geo.pct_docs_any}\% of SLTC documents and in
\eix{geo.in_pct_docs_any}\% of a sample of \eix{geo.in_docs} Indian news
documents. Each regional stratum writes mainly about its own region. The
Northern and Eastern provinces receive \eix{geo.ne_northern}\%
[\eix{geo.ne_northern_lo}, \eix{geo.ne_northern_hi}] of the district mentions
in Northern outlets and \eix{geo.ne_eastern}\% [\eix{geo.ne_eastern_lo},
\eix{geo.ne_eastern_hi}] in Eastern outlets, against \eix{geo.ne_national}\%
[\eix{geo.ne_national_lo}, \eix{geo.ne_national_hi}] in national outlets and
\eix{geo.ne_upcountry}\% [\eix{geo.ne_upcountry_lo}, \eix{geo.ne_upcountry_hi}]
in Upcountry outlets (only \eix{geo.n_outlets_upcountry} outlets).

\begin{figure*}[t]
\centering
\includegraphics[width=\textwidth]{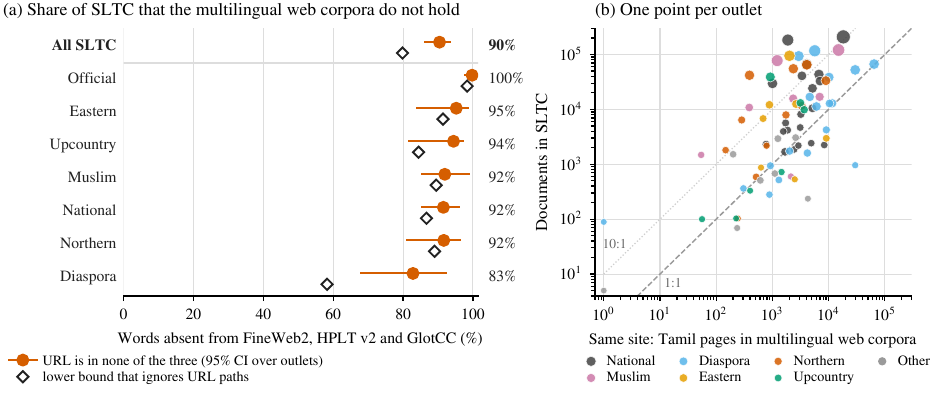}
\caption{How much of SLTC is missing from the Tamil pages of FineWeb2,
HPLT~v2 and GlotCC. (a)~Share of SLTC words at URLs in none of the three
(filled circle, 95\% interval over outlets). The open diamond is a lower bound
that ignores URL paths. (b)~One point per news, blog or opinion outlet. Above
the dashed (1:1) or dotted (10:1) line, SLTC holds more documents, or ten times
more, than the three corpora together hold pages. Marker area grows with the
outlet's words in SLTC.}
\label{fig:e9-novelty}
\end{figure*}

\paragraph{What SLTC adds (Figure~\ref{fig:e9-novelty}).}
We compared every SLTC URL with the full Tamil URL lists of FineWeb2
(\eix{nov.rows_fineweb2} pages), HPLT~v2 (\eix{nov.rows_hplt2}) and GlotCC
(\eix{nov.rows_glotcc}). The intervals for the shares in \S\ref{sec:sltc}
are \eix{nov.new_words_pct}\% [\eix{nov.new_words_lo},
\eix{nov.new_words_hi}] of words at URLs in none of the three, and
\eix{nov.web2022_new_words_pct}\% [\eix{nov.web2022_lo},
\eix{nov.web2022_hi}] for news, blogs and opinion up to 2022. Outlets change
their URL schemes, so URL matching can miss shared pages. The lower bound that
ignores URL paths is
\eix{nov.lb_words_pct}\% [\eix{nov.lb_words_lo}, \eix{nov.lb_words_hi}] of
words: the three corpora together hold \eix{nov.web_urls_on_sltc_sites} Tamil
pages from the sites of SLTC sources, and SLTC holds \eix{wf.released_docs}
documents. Corpora without public URL lists could not be compared, and the
same text can appear under another URL on another site.

\begin{figure*}[t]
\centering
\includegraphics[width=\textwidth]{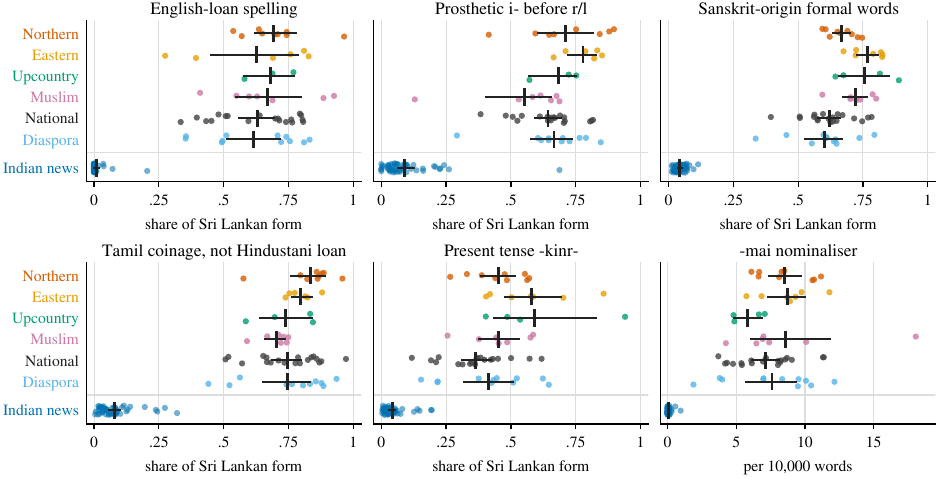}
\caption{Six conventions by stratum: the Sri Lankan strata are close to each
other and far from Indian news. Each dot is one news outlet, the
vertical bar is the mean of the outlets in a stratum, and the horizontal line
is its 95\% interval. Five panels give the share of the Sri Lankan form among
paired forms (for example \ta{டொலர்} against \ta{டாலர்} for \emph{dollar}).
The last panel gives the rate of the nominaliser \ta{-மை} per 10{,}000 words.
The forms are those of Table~\ref{tab:profile}. Text is not
entity-masked here, so values differ slightly from that table.}
\label{fig:e9-variety}
\end{figure*}

\paragraph{Few differences between strata (Figure~\ref{fig:e9-variety}).}
On most conventions, the Sri Lankan strata do not differ. A permutation
test over \eix{var.n_sl_outlets} single outlets (not merged into outlet
groups here) finds a difference between the
strata on only two indices after correction for multiple tests: the Sanskrit-origin words ($q=\,$\eix{var.sanskrit_q}) and the
present tense \ta{-கின்ற-} ($q=\,$\eix{var.kinra_q}). On both, Eastern and
Upcountry outlets use the Sri Lankan form more often than national and
diaspora outlets (Sanskrit-origin share \eix{var.sanskrit_eastern} and
\eix{var.sanskrit_upcountry} against \eix{var.sanskrit_national} and
\eix{var.sanskrit_diaspora}), but these two strata have few outlets. When only
documents about Sri Lanka are counted, no index differs (smallest
$q=\,$\eix{var.lk_min_q}), so part of the difference may come from topic. The
mean of the four share families is between \eix{var.composite_sl_min_stratum} and
\eix{var.composite_sl_max_stratum} in every Sri Lankan stratum and
\eix{var.composite_indian} in Indian news. On \eix{var.n_indices_no_overlap}
of the \eix{var.n_indices} indices, no Sri Lankan outlet falls inside the
range of the \eix{var.n_in_outlets} Indian outlets. Diaspora outlets are
somewhat lower than homeland outlets (\eix{hd.composite_diaspora} against
\eix{hd.composite_homeland}), but the difference of \eix{hd.composite_diff}
[\eix{hd.composite_lo}, \eix{hd.composite_hi}] is not reliable. These indices
concern written conventions only, not speech.

\begin{figure*}[t]
\centering
\includegraphics[width=\textwidth]{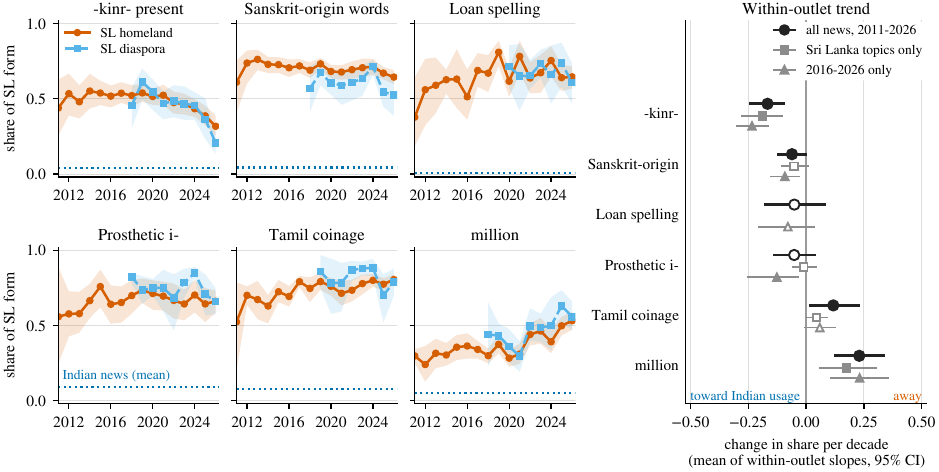}
\caption{Conventions over time, 2011 to 2026. Left: yearly mean share of
the Sri Lankan form over homeland and diaspora news outlets (95\% intervals,
years with at least three outlets of 50 or more sampled documents). Dotted:
Indian mean. Right: mean within-outlet change per decade for all news,
documents about Sri Lanka, and 2016--2026. Filled markers: interval excludes
zero.}
\label{fig:e9-drift}
\end{figure*}

\paragraph{Slow and partial drift (Figure~\ref{fig:e9-drift}).}
We analyse drift in three variants: all news, only documents about Sri
Lanka, and only 2016--2026. One of the six conventions moves toward Indian
usage in all three variants. The share of the present-tense form
\ta{-கின்ற-} against \ta{-கிற-} falls by \eix{dr.all.kinra} per decade
[\eix{dr.all.kinra_lo}, \eix{dr.all.kinra_hi}]. It falls in
\eix{dr.all.kinra_neg} of \eix{dr.all.kinra_n} outlets
($q=\,$\eix{dr.all.kinra_q}). The share of Sanskrit-origin formal words falls
slightly (\eix{dr.all.sanskrit} per decade, $q=\,$\eix{dr.all.sanskrit_q}),
but not reliably when only documents about Sri Lanka are counted
(\eix{dr.lk.sanskrit} [\eix{dr.lk.sanskrit_lo}, \eix{dr.lk.sanskrit_hi}]).
The other conventions show no trend that holds in all three variants. The use of
\emph{million} instead of \emph{lakh} and \emph{crore} rises in all three
variants (\eix{dr.all.million} [\eix{dr.all.million_lo},
\eix{dr.all.million_hi}], documents about Sri Lanka only:
$q=\,$\eix{dr.lk.million_q}), which is a move away from Indian usage. Even the
falling form stays far from the Indian
level: the \ta{-கின்ற-} share goes from \eix{dr.kinra_first3} in an outlet's
first three years to \eix{dr.kinra_last3} in its last three, and the Indian
mean is \eix{dr.kinra_indian}. We cannot compare text before and after 2009:
only \eix{cov.news_sources_pre2009} of the \eix{cov.news_sources} news
sources have 50 or more documents from before 2009
(\eix{cov.news_docs_pre2009} news documents in all).

\paragraph{Filter bias (Figure~\ref{fig:e9-filter} in \S\ref{sec:audit}).}
The bias does not depend on one cut-off. At every threshold, the perplexity
filter removes a larger share of Sri Lankan news than of Indian news. A filter that drops 10\%
of the pool removes \eix{flt.all.sl10}\% [\eix{flt.all.sl10_lo},
\eix{flt.all.sl10_hi}] of Sri Lankan news and \eix{flt.all.in10}\%
[\eix{flt.all.in10_lo}, \eix{flt.all.in10_hi}] of Indian news, a ratio of
\eix{flt.all.ratio10} [\eix{flt.all.ratio10_lo}, \eix{flt.all.ratio10_hi}],
and \eix{flt.len.ratio10} [\eix{flt.len.ratio10_lo},
\eix{flt.len.ratio10_hi}] when document length is matched. At the cut-offs of CCNet, CulturaX and Sangraha the
ratio is 3.0--5.6 with the Wikipedia model and 4.2--70.1 with the Indian-news
model. Named entities do not explain the gap. We masked names, institution
terms and the concept words of \S\ref{sec:divergence} in the news documents and
in the text the reference models are trained on, and retrained both models.
The ratio at the three cut-offs is then 3.4--6.6 with the Wikipedia model and
4.2--50.6 with the Indian-news model. Topic still differs between the two
countries and may contribute, as it would in any real filter. With the Wikipedia model and CulturaX's
90th-percentile cut-off, the filter removes 11.7\% of Sri Lankan and 2.1\% of
Indian news documents. With a model trained on Indian news and Sangraha's
80th-percentile cut-off, it removes 84\% and 20\%. The largest ratio, for the
Indian-news model with CulturaX's cut-off, rests on few documents: that filter
removes 39 of 22,670 Indian news documents.

\section{Tools: Data, Methods and Full Results}
\label{app:tools}

All three tools are trained on \sltc\ on a laptop CPU. They use documents
marked clean and eligible for training. Outlets with a common owner form one
group, and a group is either training or test text, never both. Indian text
comes from the comparison sample of \S\ref{sec:insample}. It is used for
evaluation, and the spell checker also counts its word forms so that it
accepts Indian spellings as valid. No Indian text is used to train the
tokenizer or the word completer. No large language model was run as a baseline.

\paragraph{Tokenizer.}
The training sample has 42.8M words (230,988 documents). Sources whose genre is news hold 81\% of the
corpus, so the word budget is spread over strata, and over outlet groups
inside a stratum, in proportion to size$^{0.3}$. No group supplies more than
5\%. News is 66\% of the sample. For each stratum, 20\% of the groups (28 in
all) are held out. An \emph{akshara} is a written syllable unit, such as a consonant with its
vowel sign. Before training, each Tamil akshara is written as one private-use
character, so the trainer can only build pieces from whole aksharas. Pieces
are mapped back to normal Unicode afterwards. We train
SentencePiece unigram models with byte fallback at 32k, 48k and 64k pieces and
use 48k. Evaluation text is up to 200 documents per group, cut to 300 words
(4,714 Sri Lankan passages and 9,253 from Indian news). Table~\ref{tab:tokfull}
gives tokens per word as means over groups. Every passage is reproduced
exactly after encoding and decoding. Latin letters fall back to bytes (0.36\%
of tokens on Sri Lankan text). On a smaller held-out set of nine Sri Lankan
groups with few news outlets and several thin strata, Agaram and our tokenizer
do not differ ($-0.6\%$, 95\% interval $-5.5$ to $+4.2$).
The reference tokenizers are those of public checkpoints: Agaram-2.5B
\citep{kumaresan2026agaram}, IndicBERT~v2
\citep{doddapaneni-etal-2023-towards}, MuRIL \citep{khanuja2021muril},
Tamil-LLaMA \citep{balachandran2023tamilllama}, XLM-R
\citep{conneau-etal-2020-unsupervised}, Gemma-2 \citep{gemma2024gemma2},
Qwen2.5 \citep{qwen2024qwen25}, Aya-Expanse \citep{dang2024ayaexpanse} and
Llama-3.1 \citep{grattafiori2024llama3}. The others have no paper that we
know of and are identified by their Hugging Face repositories:
\nolinkurl{mvbalaji/1111AI-Tamil1B-tokenizer},
\nolinkurl{sarvamai/sarvam-1}, \nolinkurl{sarvamai/sarvam-30b},
\nolinkurl{google/gemma-4-E4B-it}, \nolinkurl{Qwen/Qwen3.5-9B} and
\nolinkurl{skyblanket/tamil-800m-base}.

\begin{table}[t]
\centering\footnotesize
\setlength{\tabcolsep}{3pt}
\begin{tabular}{@{}lrccc@{}}
\toprule
Tokenizer & Vocab. & SL & IN & In-akshara \\
\midrule
\sltc\ 32k (ours) & 32k & 1.80 & 1.71 & 0.0 \\
\sltc\ 48k (ours) & 48k & 1.72 & 1.63 & 0.0 \\
\sltc\ 64k (ours) & 64k & 1.67 & 1.59 & 0.0 \\
\midrule
Agaram-2.5B & 64k & 1.77 & 1.56 & 16.2 \\
IndicBERT v2 & 250k & 1.81 & 1.58 & 7.6 \\
MuRIL & 197k & 1.94 & 1.72 & 5.3 \\
1111AI-Tamil1B & 56k & 2.09 & 1.74 & 7.3 \\
Tamil-LLaMA & 48k & 2.54 & 2.20 & 3.8 \\
XLM-R & 250k & 2.60 & 2.31 & 7.2 \\
Gemma-4 & 262k & 2.67 & 2.31 & 12.0 \\
Sarvam-1 & 68k & 2.71 & 2.38 & 12.8 \\
Gemma-2 & 256k & 4.54 & 4.19 & 22.1 \\
Qwen3.5 & 248k & 4.61 & 4.21 & 23.9 \\
Tamil-800M & 32k & 7.13 & 6.63 & 47.6 \\
Qwen2.5 & 152k & 10.55 & 9.92 & 35.4 \\
Aya-Expanse & 255k & 10.79 & 10.10 & 35.2 \\
Llama-3.1 & 128k & 12.98 & 12.06 & 35.5 \\
\bottomrule
\end{tabular}
\caption{Tokens per word on held-out Sri Lankan text of all strata (SL) and on
Indian news (IN), as means over outlet groups, and the share of token
boundaries that fall inside an akshara on SL text (\%). Sarvam-30B gives the
same tokens as Gemma-4.}
\label{tab:tokfull}
\end{table}

\paragraph{Spell checker.}
Whole outlet groups are split into training (99 Sri Lankan sources, 252.8M
words), development (10 outlets) and test (10 outlets, one or two per
stratum). Six Indian groups form the Indian test set. The word list holds
1.33M valid word forms: a form is valid if it occurs at least three times in
at least two sources. Of these, 30,411 are valid through Indian text only. The
language model is a word-bigram model with stupid backoff (a simple
unnormalised back-off scheme), trained on 62.1M words sampled so that news
strata supply 73\%. Edit costs come from 3,495
probable misspellings mined from the training text. Nine exact rules repair
encoding residue before checking. The test set has 2,313 Sri Lankan and 1,200
Indian sentences, each with one generated error. All settings were tuned on
the development outlets. In correct Sri Lankan sentences the checker flags
4.64 words per 1,000. In a model-assisted reading of 60 such flags, the
source word was itself misspelled in 47. The checker corrects about
half of the errors that produce another existing word, and it is weaker than
the dictionary baseline on \ta{ல}/\ta{ள}/\ta{ழ}-type confusions and print
look-alikes. It takes 114~MB on disk and checks about 6,400 words per second.
We did not compare other Tamil spell checkers.

\paragraph{Word completer.}
The completer suggests three words before every keystroke: inside a word,
words that start with the typed characters, and after a space, guesses for the
next word. It is a word-trigram model with interpolated Kneser--Ney smoothing,
pruned by count cut-offs and stored as memory-mapped arrays. It is trained on
127.0M words of documents labelled \emph{variety} (Sri Lankan Tamil writing).
Adding the other documents of Sri Lankan outlets raised the score on Indian
news by 4.5 points and lowered it on Sri Lankan news by 0.5, so they are left
out. Twenty-five owner groups are
held out (7 news, 18 other), and vocabulary and cut-offs were tuned on
separate development documents from these outlets. Evaluation simulates a user
who types code point by code point and accepts a correct suggestion with one
key. Keystroke savings are the share of keys saved
\citep{trnka-mccoy-2008-evaluating}. The default model (300k words, 27.8~MB)
saves 51.9\% [50.4, 53.7] of keystrokes on Sri Lankan news, 38.3\% [35.8,
40.8] on other Sri Lankan text and 42.2\% [40.2, 43.9] on Indian news
(intervals over outlets). A frequency list with the same vocabulary saves
40.8\%, 31.9\% and 35.0\%, and a 16~MB model saves 50.5\%, 36.9\% and 41.0\%.
With equal amounts of training text (3.25M words), a model trained on Sri
Lankan news saves 47.3\% on Sri Lankan news and one trained on Indian news
31.7\%. On Indian news the order reverses (36.9\% against 44.8\%). A query
takes under 0.5~ms at the 99th percentile. Because outlets share agency copy,
6.9\% of the Sri Lankan news test sentences also occur in the training text.
Without them the score is 51.6\%. No
keyboard layout is modelled.

\paragraph{Results per stratum.}
Table~\ref{tab:toolstrata} splits the three evaluations by stratum. Our
tokenizer needs the fewest tokens per word on all six news strata and on
official text. It loses to Agaram on culture sites and to IndicBERT~v2 on old
books (heritage 2.39 against 2.33, literature 2.86 against 2.35, one outlet
group each). The spell checker beats the frequency dictionary in every
stratum, and it is weakest on Upcountry and culture text. The completer saves
49.8--54.3\% of keystrokes on news and less on other text (33.7--44.5\%).
Most strata have only one or two held-out outlets per tool, so these values
describe outlets more than strata.

\begin{table}[!htb]
\centering\small
\setlength{\tabcolsep}{3pt}
\begin{tabular}{@{}lcccccc@{}}
\toprule
 & \multicolumn{2}{c}{Tokens/word} & \multicolumn{2}{c}{Spell $F_{0.5}$} & \multicolumn{2}{c}{Keys saved, \%} \\
\cmidrule(lr){2-3}\cmidrule(lr){4-5}\cmidrule(l){6-7}
Stratum & ours & Agaram & ours & dict. & ours & freq. \\
\midrule
National  & 1.59 & 1.63 & 0.81 & 0.60 & -- & -- \\
Northern  & 1.61 & 1.70 & 0.82$^\dagger$ & 0.67 & 51.5$^\dagger$ & 40.0 \\
Eastern   & 1.56 & 1.67 & 0.74$^\dagger$ & 0.57 & 52.2$^\dagger$ & 41.1 \\
Upcountry & 1.52 & 1.61 & 0.69$^\dagger$ & 0.48 & 54.3$^\dagger$ & 42.1 \\
Muslim    & 1.56 & 1.63 & 0.86$^\dagger$ & 0.67 & 49.8$^\dagger$ & 39.9 \\
Diaspora  & 1.70 & 1.71 & 0.83 & 0.63 & 52.3 & 41.0 \\
Official  & 2.02$^\dagger$ & 2.39 & 0.86$^\dagger$ & 0.67 & -- & -- \\
Culture   & 1.77 & 1.72 & 0.68$^\dagger$ & 0.46 & -- & -- \\
\bottomrule
\end{tabular}
\caption{Tool results per stratum on held-out outlets (dict.: frequency
dictionary; freq.: frequency list). $^\dagger$: one held-out outlet or
outlet group. --: no test text.}
\label{tab:toolstrata}
\end{table}

\end{document}